%% file: main.tex
\RequirePackage{fix-cm}
\documentclass[10pt,letterpaper]{article}
\pdftrailerid{}
\usepackage[T1]{fontenc}
\usepackage[letterpaper,left=1.05in,right=1.05in,top=1.02in,bottom=1in,includefoot,footskip=23pt]{geometry}
\usepackage{amsmath,amssymb,amsfonts,amsthm}
\usepackage{times}
\usepackage{courier}
\usepackage[scaled=.94]{helvet}
\usepackage{microtype,graphicx,booktabs,array,multirow,float,adjustbox,placeins}
\usepackage[table,dvipsnames]{xcolor}
\usepackage{tcolorbox}
\usepackage{tikz}
\usepackage{caption,subcaption}
\usepackage[numbers,sort&compress]{natbib}
\usepackage{titlesec,fancyhdr}
\usepackage[shortlabels,inline]{enumitem}
\usepackage{xspace}
\usepackage[hyphens]{url}
\definecolor{ink}{HTML}{151B2B}
\definecolor{linkblue}{HTML}{314D9A}
\definecolor{quiet}{HTML}{515969}
\definecolor{rulegray}{HTML}{CBD1DB}
\definecolor{coverink}{HTML}{1C2B34}
\definecolor{abstractfill}{HTML}{F1F4F6}
\usepackage[colorlinks,allcolors=linkblue,bookmarksnumbered,pdfdisplaydoctitle]{hyperref}
\input{authors}
\hypersetup{
 pdftitle={Gaia-VLA: A Geometric Spatial-Adaptive Vision-Language-Action Model},
 pdfauthor={\authornamesplain},
 pdfsubject={Geometric spatial guidance for vision-language-action models}
}
\titleformat{\section}{\Large\sffamily\bfseries\color{ink}}{\color{linkblue}\thesection}{.65em}{}
\titleformat{\subsection}{\large\sffamily\bfseries\color{ink}}{\thesubsection}{.65em}{}
\titleformat{\subsubsection}{\normalsize\sffamily\bfseries\color{ink}}{\thesubsubsection}{.65em}{}
\titlespacing*{\section}{0pt}{2.1ex plus .6ex minus .3ex}{.65ex}
\titlespacing*{\subsection}{0pt}{1.65ex plus .4ex minus .25ex}{.45ex}
\newcommand{\coversans}{\sffamily}
\DeclareCaptionFont{covercaption}{\fontsize{9.55}{11.7}\selectfont}
\begin{document}
\flushbottom
\noindent\includegraphics[height=26pt]{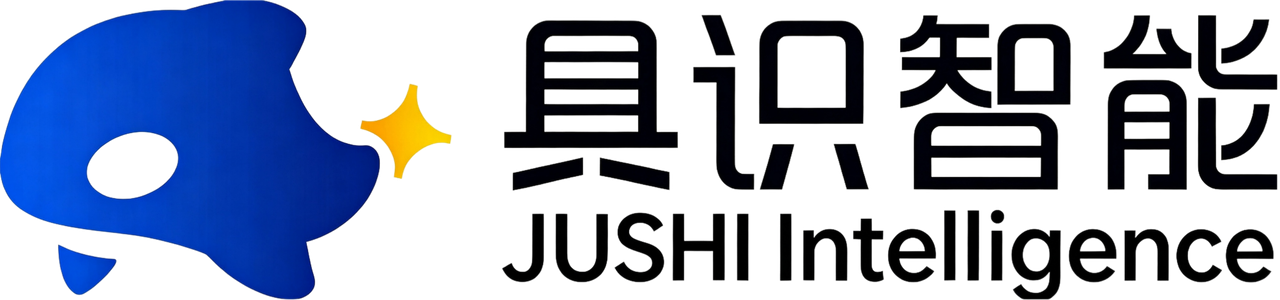}\par
\vspace{15pt}
\noindent\resizebox{\linewidth}{!}{\coversans\bfseries\fontsize{18.05}{21.5}\selectfont\color{coverink}Gaia-VLA: A Geometric Spatial-Adaptive Vision-Language-Action Model}\par
\vspace{7pt}{\color{rulegray}\hrule height .45pt}
\vspace{8pt}
{\noindent\coversans\bfseries\fontsize{10.2}{12.5}\selectfont\color{coverink}\authornames\par}
\vspace{4pt}
{\noindent\fontsize{9.6}{12}\selectfont\color{quiet}\textsuperscript{1}\,\raisebox{-1.2pt}{\includegraphics[height=9pt]{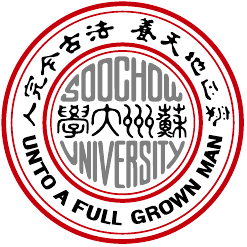}}\hspace{3pt}\authoraffiliation\par}
\vspace{4pt}
{\noindent\fontsize{9}{11}\selectfont\color{quiet}
First author\enspace\href{mailto:20234027009@stu.suda.edu.cn}{\nolinkurl{20234027009@stu.suda.edu.cn}} (Xin Liu)\\
\mbox{\textsuperscript{*}Corresponding authors:\enspace\href{mailto:qctan@suda.edu.cn}{\nolinkurl{qctan@suda.edu.cn}} (Qichen Tan);\enspace\href{mailto:pfchao@suda.edu.cn}{\nolinkurl{pfchao@suda.edu.cn}} (Pingfu Chao)}\\
Project page:\enspace\href{https://xxinliu.github.io/Gaia-VLA-project/}{\nolinkurl{https://xxinliu.github.io/Gaia-VLA-project/}}\par}
\vspace{11pt}
\begin{tcolorbox}[width=\linewidth,colframe=abstractfill,colback=abstractfill,boxrule=0pt,arc=6pt,outer arc=6pt,boxsep=0pt,left=13pt,right=13pt,top=10pt,bottom=11pt,before skip=0pt,after skip=0pt]
{\coversans\fontsize{8.1}{10}\selectfont\color{quiet}\textls[130]{ABSTRACT}\par}
\vspace{4.5pt}
{\noindent\color{coverink}\fontsize{10.3}{12.8}\selectfont\input{abstract}\par}
\end{tcolorbox}
\vspace{10pt}
\suppressfloats[t]
{\captionsetup{hypcap=false,font=covercaption,margin=6pt,labelfont={sf,bf,color=coverink}}\input{teaser}}
\input{sec/Introduction}
\input{sec/RELATED_WORK}
\input{sec/Preliminaries}
\input{sec/METHOD}
\input{sec/EXP}
\begin{samepage}
\input{sec/Conclution}
\par
\end{samepage}
\par\medskip
\phantomsection\addcontentsline{toc}{section}{References}
{\small\bibliographystyle{ieeenat_fullname}\bibliography{main}}
\clearpage
\appendix
\setcounter{figure}{0}\setcounter{table}{0}\setcounter{equation}{0}
\renewcommand{\thefigure}{S\arabic{figure}}\renewcommand{\thetable}{S\arabic{table}}\renewcommand{\theequation}{S\arabic{equation}}
\renewcommand{\theHfigure}{supp.\arabic{figure}}\renewcommand{\theHtable}{supp.\arabic{table}}\renewcommand{\theHequation}{supp.\arabic{equation}}
\phantomsection\addcontentsline{toc}{section}{Supplementary Material}
{\noindent\sffamily\footnotesize\color{quiet}Gaia-VLA\par}\vspace{3pt}
{\noindent\LARGE\bfseries\color{ink}Supplementary Material\par}\vspace{8pt}
\input{sec/X_suppl}
\end{document}

%% file: authors.tex
\newcommand{\authornames}{Xin Liu\textsuperscript{1}, Qichen Tan\textsuperscript{1,*}, Ziyi Liu\textsuperscript{1}, Pingfu Chao\textsuperscript{1,*}, Zhijun Li\textsuperscript{1}}
\newcommand{\authornamesplain}{Xin Liu, Qichen Tan, Ziyi Liu, Pingfu Chao, Zhijun Li}
\newcommand{\authoraffiliation}{Soochow University}

%% file: abstract.tex
Vision-language-action (VLA) models have shown strong performance in robotic manipulation, but their performance can degrade when camera viewpoints and object poses differ from those encountered during training. 
Existing VLAs enhance spatial perception through multi-view fusion or explicit geometric representations, yet often cannot effectively model the relative geometry between visual observations and the robot's end-effector or integrate this geometry into action generation. 
To address this limitation, we propose Gaia-VLA, a hierarchical VLA framework with Visual–Action Spatial Guidance. 
Gaia-VLA transforms spatial geometric embeddings corresponding to external-view image regions into the end-effector coordinate frame, with global task semantics extracted by a vision-language model (VLM). 
With a task-guided geometry-aware attention mechanism, the model jointly fuses global task semantics, explicit visual-action geometric representations, and local observations for low-level action generation. 
This builds an explicit spatial bridge between high-level task understanding and local action execution. 
We evaluate Gaia-VLA on robosuite, ManiSkill, LIBERO-Spatial, and a real robotic platform. 
Across three simulation benchmarks, Gaia-VLA achieves the highest average success rates among the compared baselines under all three out-of-distribution settings. 
Under jointly unseen object and camera poses, Gaia-VLA achieves an average success rate of 59.3\%, outperforming the representative geometry-aware VLA baseline and a large-scale VLA model by 7.3\% and 14.3\%, respectively.

%% file: teaser.tex
\begin{figure}[t]
    \centering
    \includegraphics[width=0.684\linewidth]{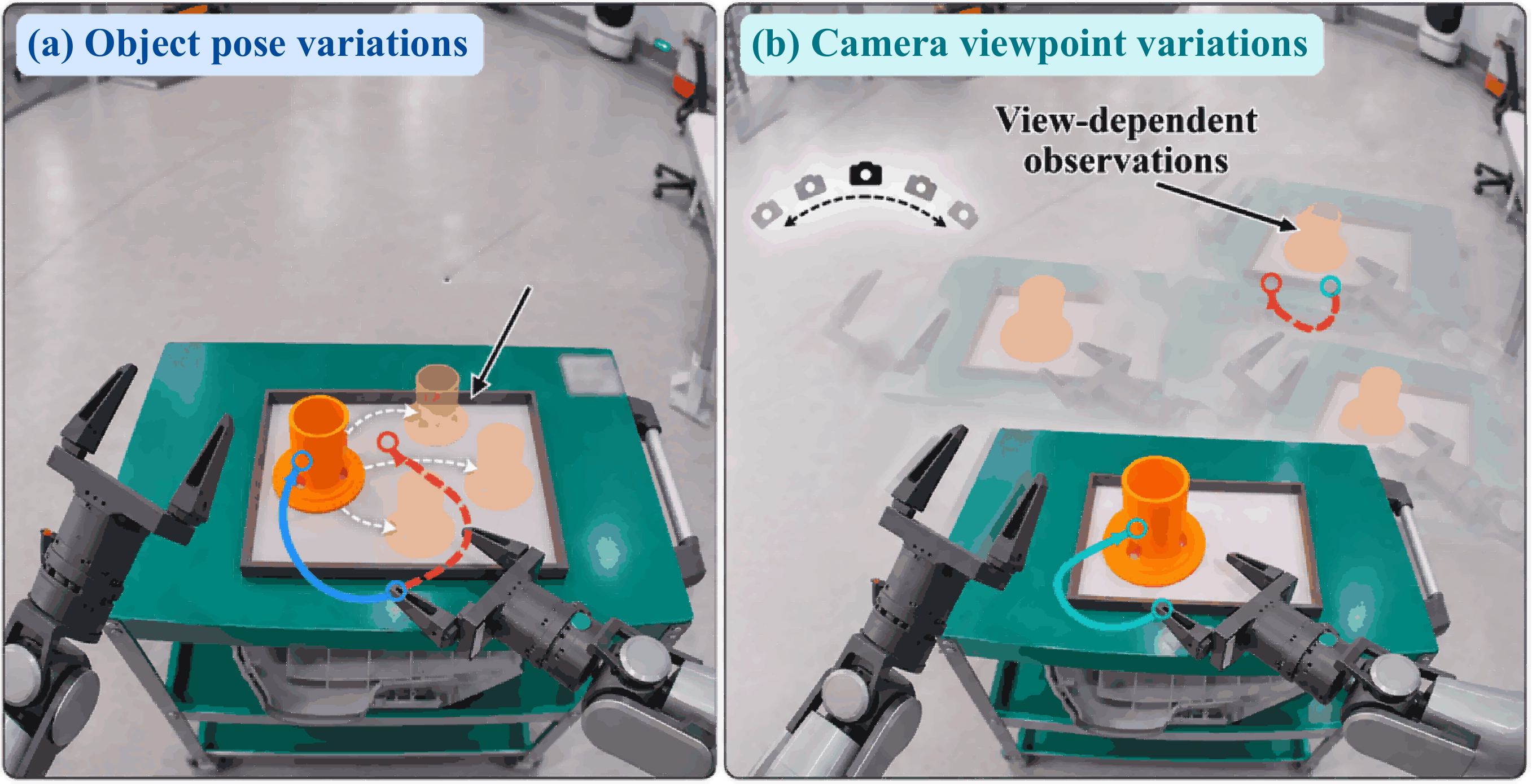}
    \caption{\textbf{Spatial variations in robotic manipulation.} \textbf{(a)} Changes in target object poses alter their spatial relationships with the robot. \textbf{(b)} Changes in camera viewpoints alter the visual projection of the scene without changing the underlying robot-object configuration.}
    
    \label{fig:intro_motivation}
\end{figure}

%% file: sec/Introduction.tex
\section{Introduction}

Vision-Language-Action (VLA) models leverage pretrained vision-language representations to predict robot action sequences~\cite{rt2,openvla}, with recent approaches employing diffusion~\cite{discretediffusionvla} or flow matching for action generation~\cite{pi0}. However, during real-world deployment, the poses of target objects and cameras may differ from those in the training data due to changes in workspace layouts, task configurations, or camera placements. Changes in target object poses alter their spatial relationships with the robot, as illustrated in Fig.~\ref{fig:intro_motivation} (a). In contrast, changes in camera poses alter the visual projection of the scene even when the underlying robot-object configuration remains unchanged, as shown in Fig.~\ref{fig:intro_motivation} (b). When these variations fall outside the training distribution, the resulting unfamiliar visual observations or spatial configurations can degrade manipulation performance ~\cite{versacamvla}.

Existing studies have explored two main directions to improve spatial generalization in VLA policies, multi-view perception and explicit geometric modeling. Multi-view approaches combine global and local observations through feature fusion or hierarchical architectures to support task-level understanding and fine-grained manipulation~\cite{bfa,worldtowrist, egocevr}. Geometry-aware approaches incorporate 3D positional encodings, camera pose information, or structured spatial representations to improve spatial understanding and robustness to viewpoint variations~\cite{spatialvla,camerasrpe,knowyourcamera}. However, incorporating additional visual or geometric information does not necessarily ensure that the action generation module effectively exploits the spatial relationship between visual observations and the robot's current state. This raises two questions: \textbf{\textit{which coordinate frame can effectively represent the changing spatial relationship between visual observations and the robot's end-effector, and how can task semantics guide the integration of this geometry into action generation? }}

To address these challenges, we propose Gaia-VLA, a hierarchical VLA framework that uses explicit visual-action geometry to guide action generation. Gaia-VLA transforms observation rays associated with global-view image regions into the end-effector coordinate frame. For fixed cameras, observation rays remain unchanged in the world coordinate frame, whereas their end-effector-centric representations vary with robot motion, capturing the changing relative geometry. Rather than incorporating geometric information only during visual encoding, Gaia-VLA uses the relative geometry to condition the intermediate representations of the Action Expert. Specifically, we introduce a Task-guided Geometry-aware Attention (TGA) module that combines task-conditioned global visual-semantic features with spatially aligned end-effector-relative geometric features to construct geometry-conditioned attention keys. Intermediate action representations conditioned on local-view observations serve as queries, and the attended features are incorporated through a gated residual connection to guide action generation. 

We evaluate Gaia-VLA on three simulation benchmarks, robosuite ~\cite{robosuite}, ManiSkill ~\cite{maniskill3}, and LIBERO-Spatial ~\cite{libero}, as well as a real-world robotic platform. In three simulation benchmarks, Gaia-VLA achieves average success rates of 64.7\%, 68.3\%, and 59.3\% under unseen object poses, unseen camera poses, and their joint variations, respectively. Under jointly unseen object and camera poses, Gaia-VLA outperforms SmolVLA+Pl~\cite{knowyourcamera} and the large-scale VLA model $\pi_{0.5}$ ~\cite{pi05} by 7.3\% and 14.3\%, respectively. These results indicate that Gaia-VLA improves manipulation performance under unseen object and camera configurations. Our main contributions are summarized as follows:
\begin{itemize}
    \item We propose Gaia-VLA, a hierarchical VLA framework that guides action generation with region-aligned observation rays expressed in the end-effector frame.
    \item We introduce Task-guided Geometry-aware Attention (TGA), which combines task-conditioned visual-semantic features and end-effector-relative geometry to construct attention keys. This enables intermediate representations of a local-view-conditioned Action Expert to retrieve global semantic information using relative geometric context.
    \item We evaluate Gaia-VLA on three simulation benchmarks and a real-world robotic platform. Experimental results show higher average success rates than the selected baselines under unseen object poses, unseen camera poses, and their joint variations, while ablation studies demonstrate the benefits of the proposed geometric representation and injection strategy.
\end{itemize}

%% file: sec/RELATED_WORK.tex
\section{Related Work}

\subsection{Multi-View Perception and Fusion}
Multi-view observations provide complementary scene-level and local interaction information for robotic manipulation~\cite{octo,RDT,smolvla,grootn1,mvp3d_cvpr25}. BFA~\cite{bfa} estimates the importance of different camera views and reweights their visual features before fusion. Selective Perception~\cite{selectiveperception} uses task instructions and wrist-view observations to assess the relevance of different camera views and auxiliary sensory inputs, while FocusVLA~\cite{focusvla} dynamically adjusts global-local view routing based on predicted interaction intent. World-to-Wrist~\cite{worldtowrist} predicts future wrist-view latent representations conditioned on global task context. These works primarily focus on view selection, feature fusion, and representation learning, without explicitly modeling the geometric relationships between visual observations and robot actions. In contrast, Gaia-VLA exploits complementary global and local observations while incorporating explicit visual-action geometry to guide action generation.

\subsection{Explicit Spatial Geometry}
Recent works have incorporated explicit geometric representations into robotic manipulation policies to improve spatial understanding and generalization. Some works incorporate explicit 3D information through scene representations~\cite{threediffuseractor,lift3d_cvpr25}, generative world models~\cite{3dvla}, spatial alignment~\cite{3dsvla}, object-centric constraints~\cite{omnimanip}, or predictive geometric supervision~\cite{geopredict}. Other works also explore geometry-aware action generation. Camera-conditioned policies employ Plücker ray embeddings to improve robustness to viewpoint changes~\cite{knowyourcamera}. GeomVLA~\cite{geomvla} uses robot-centric 3D scene and motion representations to guide action prediction. Spatial Grafting~\cite{spatialgrafting} injects robot-relative 3D features into an Action Expert through cross-attention. These methods differ in how spatial geometric information is represented and incorporated into action generation. In this work, Gaia-VLA represents global-view observation rays in the end-effector coordinate frame and combines their relative geometry with task-conditioned semantic features to guide intermediate action representations.

\subsection{Hierarchical VLA Models}
Hierarchical VLA architectures have emerged as an important approach for integrating high-level semantic reasoning with low-level robotic control. Intermediate-guidance methods employ intermediate representations to bridge high-level task reasoning and low-level action generation~\cite{rth,hamster,hivla,hvla}. Other global-local hierarchical approaches feed global images into the VLM for scene understanding and task reasoning, while processing local images through a separate visual pathway in the Action Expert for fine-grained manipulation~\cite{hirt,hivla,egocevr,tau0vla}. Based on the global-local hierarchical architecture, Gaia-VLA uses a global VLM for task understanding and a local-view-conditioned Action Expert for fine-grained action generation. The TGA module uses end-effector-relative geometry to guide the interaction between global visual-semantic features and intermediate action representations.

%% file: sec/Preliminaries.tex
\section{Preliminaries}
Based on the observations $O_k=[I_k^g,I_k^l,S_k,L]$ obtained at control time step $k$, a robot manipulation policy predicts an action sequence of length $H$:   
\begin{equation}
 A_k =  [a_k, a_{k+1},\dots, a_{k+H-1}] = \pi_\theta (O_{k}),
\label{eq:vla_definition}
\end{equation}
where $I_k^g$ and $I_k^l$ denote the sets of images synchronously captured from global-view and local-view at step $k$, respectively. $S_k$ represents the robot proprioceptive state, and $L$ denotes the language instruction. As illustrated in Fig.~\ref{fig:intro_motivation} (a), when the object pose changes, the robot policy needs to adjust its predicted actions according to the new spatial relationship between the target object and the robot base. The target object pose in the robot base frame can be expressed as follows:
\begin{equation}
 T_{O,k}^B = (T_{B,k}^{W})^{-1}T_{O,k}^W,
\label{eq:pose_changes}
\end{equation}
where $T_{B,k}^W$ and $T_{O,k}^W$ denote the poses of the robot base and target object in the world coordinate frame, respectively. 

In contrast, camera pose changes primarily alter the visual projection of the scene, as illustrated in Fig~. \ref{fig:intro_motivation} (b). For a point $\mathbf{P}^O$ expressed in the target object's coordinate frame, its projection onto the camera image plane can be expressed as follows:
\begin{equation}
 \mathbf{u}_k^C = \mathcal{P} \left(K_C \begin{bmatrix}I_3 &\mathbf{0}\end{bmatrix}(T_{C,k}^W)^{-1}T_{O,k}^W\begin{bmatrix}
     \mathbf{P}^O \\1
 \end{bmatrix} \right),
\label{eq:Camera-pose-changes}
\end{equation}
where $K_C$ and $T_{C,k}^W$ denote the camera intrinsic matrix and the camera-to-world transformation, respectively. $\mathcal{P}$ denotes the perspective projection operation.

To explicitly represent camera observation geometry, we employ Plücker coordinates $\mathcal{L} = (\mathbf{d}, \mathbf{m})$, where $\mathbf{d}$ is the unit direction vector and $\mathbf{m}$ is the moment vector~\cite{knowyourcamera,versacamvla}. Given a homogeneous pixel coordinate $\widetilde{\mathbf{u}}_k^C = [u^C,v^C, 1]^\top$, the camera intrinsic matrix $K_C$, and the world-to-camera rotation matrix $R_{CW,k}$, the ray direction in the world coordinate frame can be computed as follows:
\begin{equation}
 \mathbf{d}_k^W = \frac{R_{CW,k}^\top K_C^{-1}  \widetilde{\mathbf{u}}_k^C}{\left \|R_{CW,k}^\top  K_C^{-1}\widetilde{\mathbf{u}}_k^C\right\|_2}.
\label{eq:Plücker}
\end{equation}
The corresponding moment vector $\mathbf{m}_k^W$ is computed as:
\begin{equation}
 \mathbf{m}_k^W = \mathbf{t}_{C,k}^W \times \mathbf{d}_k^W,
\label{eq:moment-vector}
\end{equation}
where $\mathbf{t}_{C,k}^W$ denotes the camera center in the world coordinate frame.

%% file: sec/METHOD.tex
\section{Methodology}
\subsection{Overview}
\begin{figure}[!tb]
    \centering
    \includegraphics[width=0.90\linewidth]{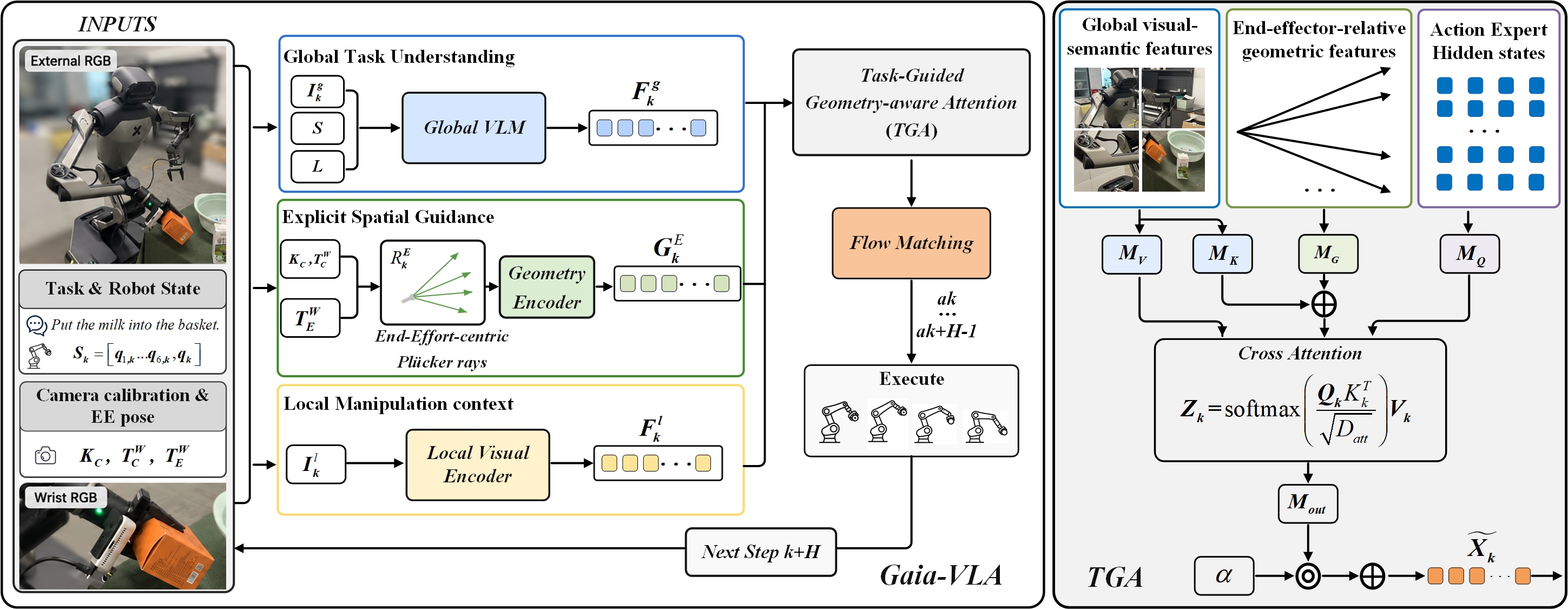}
    \caption{\textbf{(Left)} Overview of Gaia-VLA. The global VLM extracts task-conditioned features, while end-effector-centric Plücker rays provide relative geometric information. TGA combines these features with wrist-view observations to guide action generation. \textbf{(Right)} Overview of the TGA module. Task-conditioned global visual-semantic features and end-effector-relative geometric features form geometry-conditioned keys, while intermediate Action Expert representations serve as queries. The attention output is integrated through a gated residual connection.}
    
    \label{fig:framework}
\end{figure}

To establish an explicit spatial geometric connection between global task understanding and robot action generation, we propose Gaia-VLA, a hierarchical VLA framework with visual-action spatial guidance. As illustrated in Fig.~\ref{fig:framework} (left), Gaia-VLA consists of three modules, a global vision-language model (G-VLM), a Task-guided Geometry-aware Attention module (TGA), and a local-observation-conditioned Action Expert. The G-VLM extracts task-conditioned visual-semantic features $F_k^g = \pi^{G-VLM}_{\theta}(I_k^g,L, S_k)$ from global-view observations, language instructions, and proprioceptive states. 

Observation rays corresponding to global-view image regions are transformed into the end-effector coordinate frame and encoded into spatially aligned geometric features $G_k^E$. The TGA module combines global visual-semantic features and geometric features to construct geometry-aware attention keys. The Action Expert extracts fine-grained manipulation features from local-view observations and incorporates spatial guidance from TGA to generate actions $A_k$. By incorporating relative geometric guidance into action generation, Gaia-VLA improves spatial generalization to unseen object poses and camera viewpoints, without modifying the original action space.

\subsection{End-effector Centric Visual-Action Spatial Representation}
Plücker coordinates represent the spatial geometry of camera observation rays in a given reference frame. For each global-view camera $C_j$, we compute its transformation into the current end-effector coordinate frame as follows: 
\begin{equation}
    T_{C_j,k}^{E} = (T_{E,k}^{W})^{-1}T_{C_j,k}^{W}= \begin{bmatrix}R_{C_j,k}^{E}& \mathbf{t}_{C_j,k}^{E}\\\mathbf{0}^{\top} & 1
 \end{bmatrix},
\label{eef-coordinate-frame}
\end{equation}
where $T_{E,k}^{W}$ and $T_{C_j,k}^{W}$ denote the poses of the end-effector and camera $C_j$ in the world coordinate frame, respectively. $T_{C_j,k}^{E}$ is the camera-to-end-effector transformation. $R_{C_j,k}^{E}$ and $\mathbf{t}_{C_j,k}^{E}$ denote the relative rotation matrix and the camera center in the end-effector frame, respectively. 

Given a homogeneous pixel coordinate associated with image region $i$ in camera $C_j$, the observation ray is expressed in the end-effector coordinate frame by its direction and moment vectors: 
\begin{equation}
 \mathbf{d}_{j,i,k}^E = \frac{R_{C_j,k}^E   K_{C_j}^{-1} \widetilde{\mathbf{u}}_{j,i,k}^ {C_j}}{\left    \|R_{C_j,k}^E  K_{C_j}^{-1}\widetilde{\mathbf{u}}_{j,i,k}^ {C_j}      \right\|_2},
\label{eq:Plücker-eef}
\end{equation}
\begin{equation}
 \mathbf{m}_{j,i,k}^E = \mathbf{t}_{{C_j},k}^E \times \mathbf{d}_{j,i,k}^E,
\label{eq:moment-vector-mm}
\end{equation}
where $R_{C_j,k}^{E}$ denotes the rotation matrix from the camera coordinate frame to the end-effector coordinate frame:
\begin{equation}
 R_{C_j,k}^{E} =  (R_{E,k}^{W})^{\top}R_{CW,j,k}^{\top}.
\label{eq:Plücker-eef-R}
\end{equation}
For fixed cameras, expressing observation rays in the end-effector frame provides geometric features that vary with the robot's current pose and encode the relative geometry between the camera rays and the end-effector. We construct an end-effector-centric Plücker ray map $\mathcal{R}_{j,k}^E = \left\{ (\mathbf{d}_{j,i,k}^E, \mathbf{m}_{j,i,k}^E)  \right\}_i$ for each global-view camera and process it with a geometric encoder $\Phi_{Geo}$ to obtain geometric features corresponding to the image regions:
\begin{equation}
 G_k^E =  \left\{ \left[\Phi_{Geo}(\mathcal{R}_{j,k}^E) \right]_i \right\}_{j,i}.
\label{eq:Plücker-eef-G}
\end{equation}
Each geometric token is associated with the same image region as its corresponding global visual-semantic token. The geometric features and visual-semantic features preserve the same spatial ordering across global views, enabling region-wise alignment for geometry-conditioned attention.

\subsection{Task-guided Geometry-aware Attention Module}
As illustrated in Fig. \ref{fig:framework} (right), the Action Expert produces intermediate action representations $X_k \in \mathbb{R}^{N_a \times Y_a}$ conditioned on local-view features and the action generation context, where $N_a$ is the number of action-related tokens and $Y_a$ is the hidden feature dimension. These intermediate representations serve as queries $Q$ for cross-attention after a learnable linear projection.  The keys $K$ are constructed by combining task-conditioned global visual-semantic features $F_k^g$ with the corresponding end-effector-relative geometric features $G_k^E$, while the values are derived solely from the global visual-semantic features. Queries, keys, and values are defined as: 
\begin{equation}
 Q_k =  X_k  M_Q,
\label{eq:Q}
\end{equation}
\begin{equation}
 K_k = F_k^gM_K +G_k^EM_G,
\label{eq:K}
\end{equation}
\begin{equation}
 V_k = F_k^gM_V,
\label{eq:V}
\end{equation}
where $M_Q$, $M_K$, $M_G$, and $M_V$ are learnable projection matrices. Since $F_k^g$ is conditioned on the language instruction, the attention mechanism incorporates task semantics and end-effector-relative geometry through the geometry-conditioned keys, without requiring a separate task-semantic extraction branch. Using the projected queries, geometry-conditioned keys, and semantic values, the cross-attention output is computed as follows:
\begin{equation}
 Z_k =  \operatorname{Softmax} \left(  \frac{Q_kK_k^{\top}}{\sqrt{D_{att}}}     \right)V_k,
\label{eq:Z}
\end{equation}
where $D_{att}$ is the projected query and key dimension, and $Z_k$ denotes the geometry-conditioned attention output. To incorporate geometry-conditioned attention features while retaining the original action representation pathway, we employ a learnable gated residual connection. The updated intermediate action representations are defined as follows: 
\begin{equation}
 \widetilde X_k =  X_k +\alpha \odot(Z_kM_{out}),
\label{eq:XK}
\end{equation}
where $M_{out}$ is a learnable output projection matrix, $\alpha$ represents the learnable gating coefficients, and $\odot$ denotes element-wise multiplication. The gated residual connection allows the Action Expert to adjust the contribution of geometry-conditioned attention features while retaining its original representation pathway. The geometry-enhanced intermediate representations $\widetilde X_k$ are then passed to the remaining action generation layers of the Action Expert.

\subsection{Action Generation}
Given the global visual-semantic representations $F_k^g$, intermediate action representations $X_k$, and the end-effector-centric geometric features $G_k^E$, TGA produces the updated action representations $\widetilde X_k = \pi_{\theta}^{TGA}(X_k,F_k^g,G_k^E)$, where $\pi_{\theta}^{TGA}$ is the task-guided geometry-aware attention and gated residual operations. The updated representations $\widetilde X_k$ are used as input to the remaining action generation process of the Action Expert to predict an action chunk:
\begin{equation}
 \widetilde  A_k =  \mathcal{G}_{\theta}^{AE}(\widetilde X_k),
\label{eq:AKGA}
\end{equation}
where $\mathcal{G}_{\theta}^{AE}$ is the original action generation procedure of the Action Expert, including flow-matching-based action sampling. Gaia-VLA retains the original flow-matching training objective of the Action Expert~\cite{flowmatching}, without introducing an additional geometric supervision loss:
\begin{equation}
 \mathcal{L} = \mathbb{E}_{\mathcal{D}, \tau, \epsilon} \left[ \left\| v_{\theta} (A_k^\tau,\tau; \widetilde X_k) - v_{k,\tau}^{*}     \right\|_2^2   \right]
\label{eq:loss}
\end{equation}

where $\mathcal{D}$ is the demonstration dataset, $\tau$ is the flow time, and $\epsilon$ represents sampled noise. $A_k^{\tau}$ is the interpolated action sequence at flow time $\tau$, and $v_{k,\tau}^{*}$ denotes the target velocity.

%% file: sec/EXP.tex
\section{Experiments}

\subsection{Experimental Setup}
\begin{figure}[!tb]
    \centering
    \includegraphics[width=0.90\linewidth]{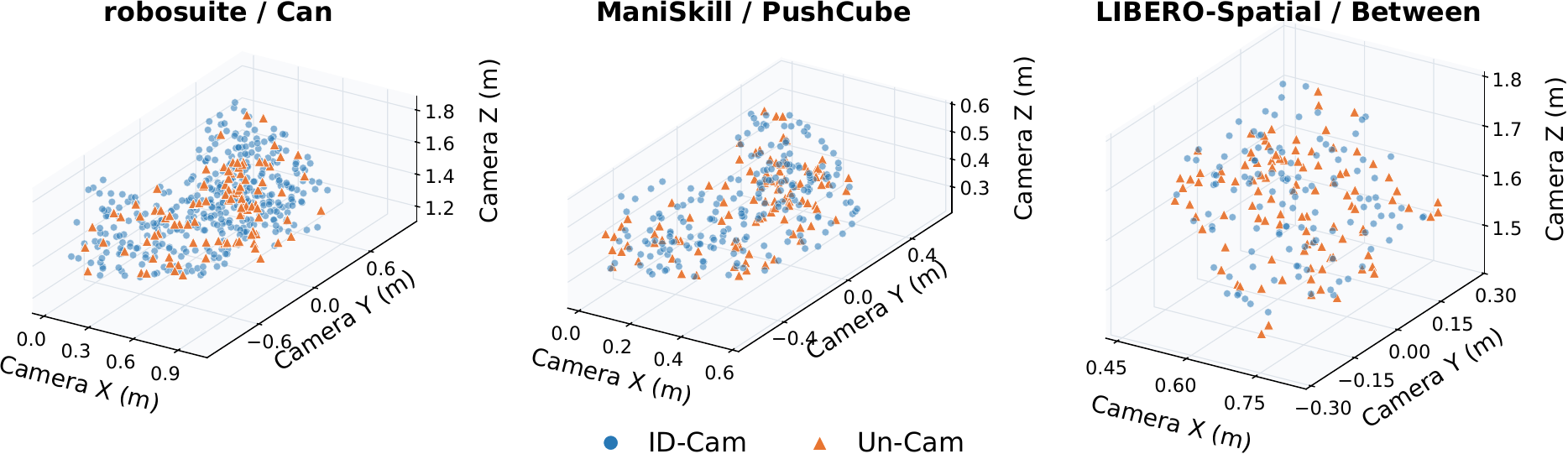}
    
    \includegraphics[width=0.90\linewidth]{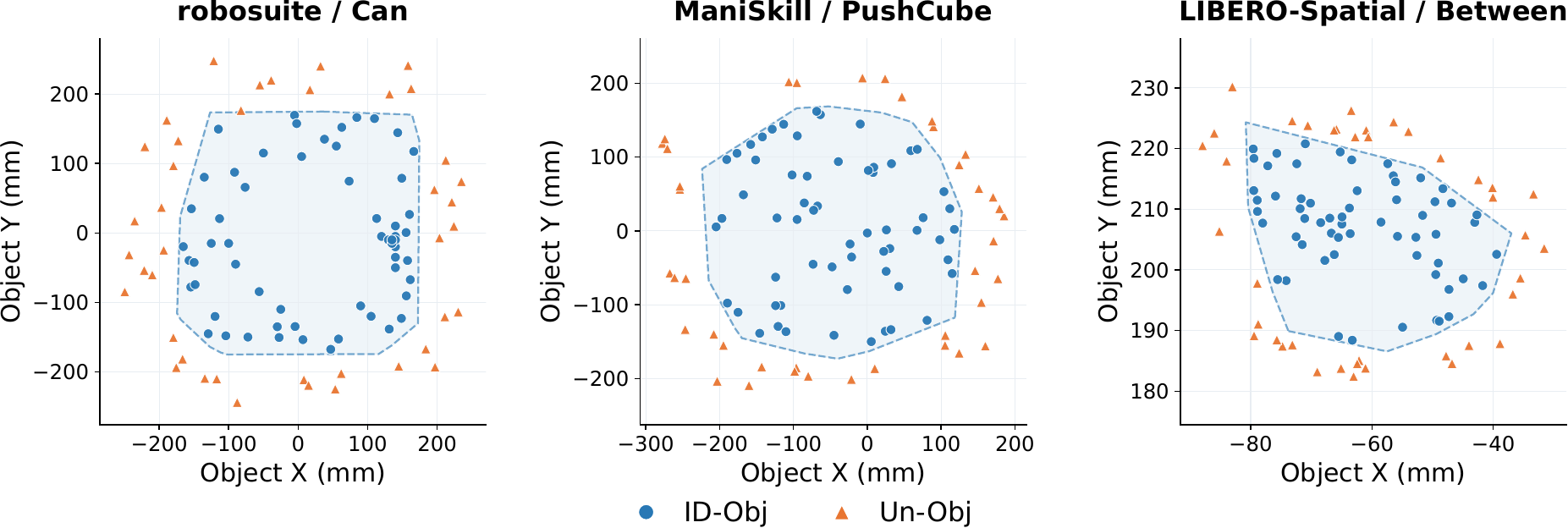}
    
    \caption{\textbf{Visualization of spatial generalization settings.}
    Camera positions (top) and object positions (bottom) are shown for representative tasks from robosuite, ManiSkill, and LIBERO-Spatial.}
    \label{fig:spatial_distribution}
\end{figure}

\begin{figure}[!tb]
    \centering
    \includegraphics[width=.52\linewidth]{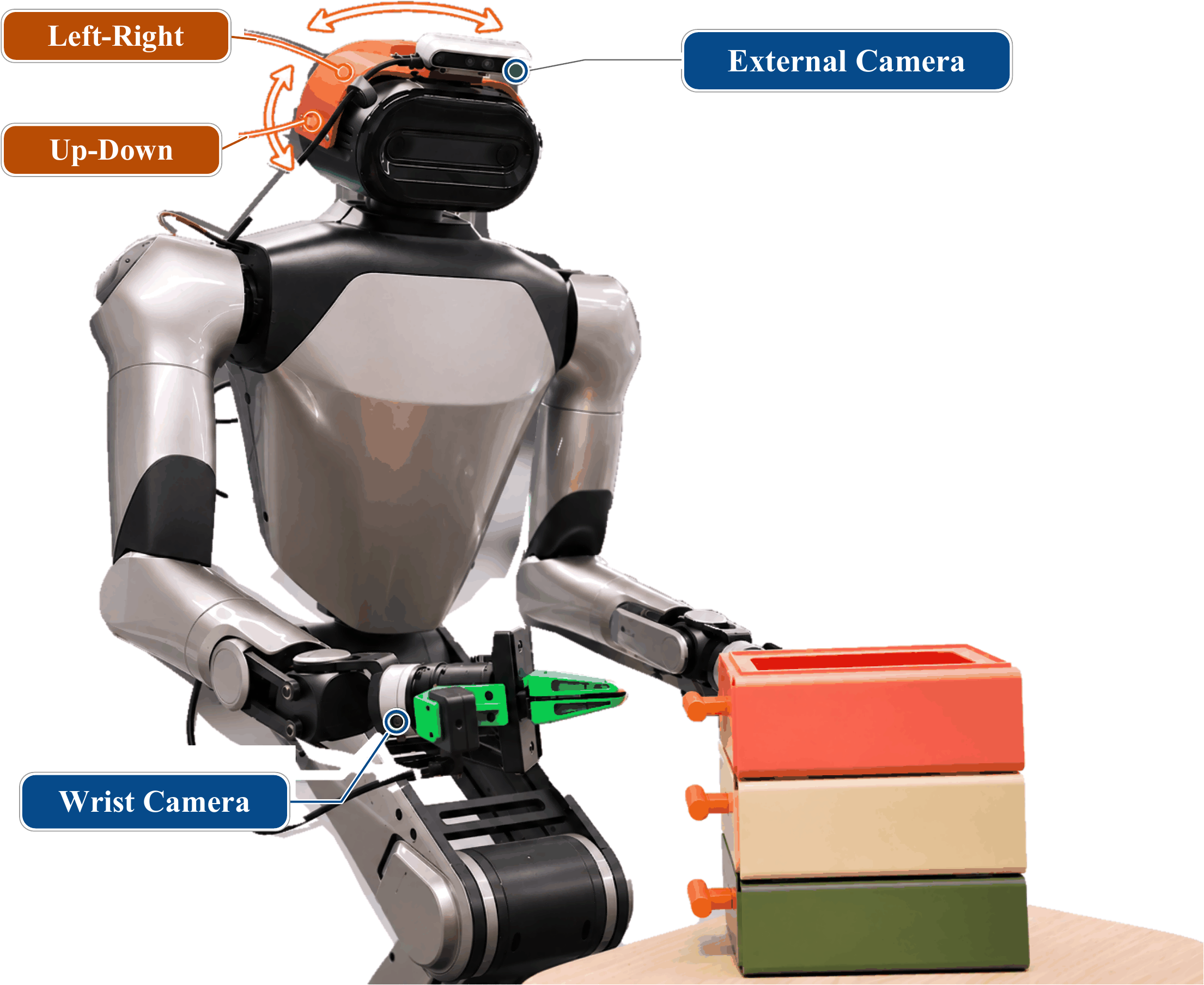}
    \caption{\textbf{Real-world robotic setup and camera viewpoint variations.} The Galaxea R1 Pro is equipped with an external camera for global observations and wrist-mounted cameras for local manipulation.}
    \label{fig:real-robot}
\end{figure}

\textbf{Benchmarks.} We evaluate Gaia-VLA on three simulation benchmarks and a real-world robotic manipulation platform. Specifically, we conduct simulation experiments on robosuite, ManiSkill, and LIBERO-Spatial, and real-world experiments on the Galaxea R1 Pro equipped with one external camera and two wrist-mounted cameras, as shown in Fig.~\ref{fig:real-robot}. To evaluate spatial generalization, we consider four evaluation settings, in-distribution object and camera poses (ID-ObjCam), unseen object poses (Un-Obj), unseen camera poses (Un-Cam), and jointly unseen object and camera poses (Un-ObjCam). As illustrated in Fig.~\ref{fig:spatial_distribution}, we visualize the object and camera pose distributions using one representative task from each benchmark. For each evaluation episode under each setting, the target object and camera poses are randomly sampled from their corresponding in-distribution or unseen regions, while the camera pose remains fixed throughout the episode. The unseen regions are excluded from task-specific training, and geometric features are recomputed for each evaluation episode using the corresponding camera extrinsics.

\noindent
\textbf{Comparison Baselines.} We compare Gaia-VLA with five manipulation policies, Action Chunking Transformer (ACT)~\cite{act}, Diffusion Policy (DP) ~\cite{diffusionpolicy}, SmolVLA ~\cite{smolvla}, SmolVLA with explicit Plücker encoding (SmolVLA+Pl) ~\cite{knowyourcamera}, and $\pi_{0.5}$ ~\cite{pi05}. For SmolVLA+Pl, we adopt the Plücker-based camera conditioning method in~\cite{knowyourcamera} and additionally incorporate wrist-camera images into the VLM. 

\noindent
\textbf{Metrics.} We use task success rate (SR) as the primary evaluation metric and report the average success rate across tasks for each benchmark. To measure performance degradation under spatial variations, we compute the success-rate drop relative to the ID-ObjCam setting as $\Delta_{OOD} =SR_{ID} -SR_{OOD} $ .

\subsection{Main Results}

\subsubsection{In-distribution Performance}
\begin{figure}[!tb]
    \centering
    \includegraphics[width=\textwidth]{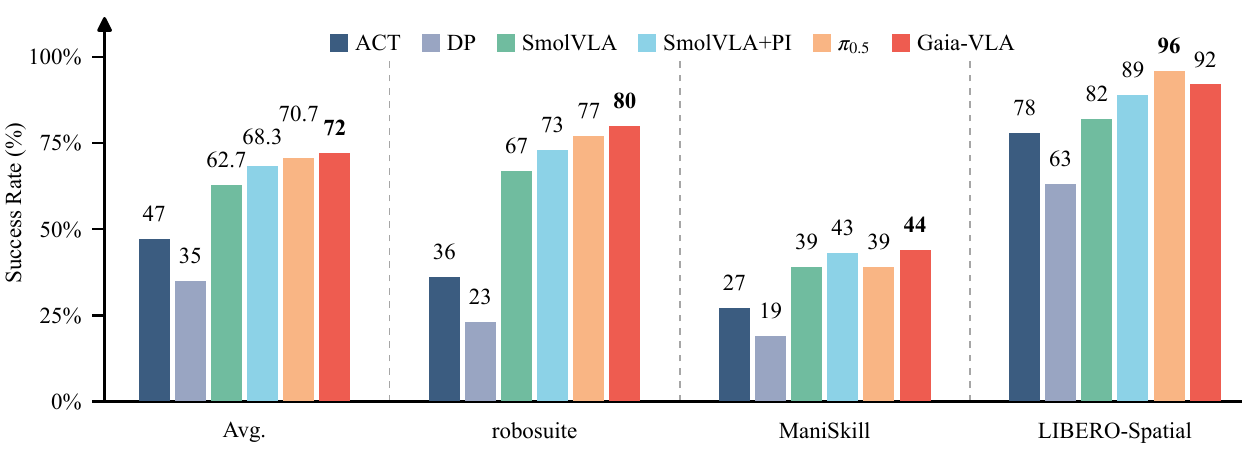}
    \caption{\textbf{Comparison of in-distribution manipulation performance (ID-ObjCam).} Success rates (\%) of six manipulation policies on robosuite, ManiSkill, and LIBERO-Spatial under in-distribution object and camera configurations. Avg. denotes the unweighted mean across the three benchmarks. Gaia-VLA achieves the highest average success rate of 72.0\%, with the best performance on robosuite and ManiSkill, while $\pi_{0.5}$ performs best on LIBERO-Spatial.}
    \label{fig:id_results}
    \end{figure}

Fig.~\ref{fig:id_results} compares Gaia-VLA with five baseline policies under the ID-ObjCam setting across the three simulation benchmarks. Gaia-VLA achieves the highest average success rate of 72.0\%, outperforming ACT, DP, SmolVLA, SmolVLA+Pl, and $\pi_{0.5}$ by 25.0\%, 37.0\%, 9.3\%, 3.7\%, and 1.3\%, respectively. 

Compared with ACT, DP, and SmolVLA, Gaia-VLA achieves higher success rates across all three benchmarks. These policies primarily rely on end-to-end visual-action mapping, whereas Gaia-VLA adopts a hierarchical architecture, enabling more effective task understanding and visual-action spatial alignment. Compared with SmolVLA, SmolVLA+Pl improves the average success rate from 62.7\% to 68.3\% by incorporating explicit geometric information. Gaia-VLA further increases the average success rate to 72.0\% by using end-effector-relative geometric information to guide intermediate action representations. On LIBERO-Spatial, $\pi_{0.5}$ and Gaia-VLA achieve success rates of 96.0\% and 92.0\%, respectively. This may be partly explained by the pretraining of $\pi_{0.5}$ on diverse robot and multi-modal datasets, which could help it interpret spatial instructions and translate them into actions.

\subsubsection{Out-of-distribution Spatial Generalization}
As shown in Tab.~\ref{tab:spatial_generalization}, all six policies exhibit performance degradation under unseen spatial configurations, with the largest average success-rate drops observed under the Un-ObjCam setting. Gaia-VLA achieves the highest average success rates of 64.7\%, 68.3\%, and 59.3\% under Un-Obj, Un-Cam, and Un-ObjCam, respectively. Moreover, Gaia-VLA exhibits the smallest average success-rate drops of 7.3, 3.7, and 12.7 across these three settings, respectively. 

\begin{table}[!htbp]
    \centering
    \caption{\textbf{Spatial generalization results on three simulation benchmarks.}
    Success rates (SR, \%) are reported for unseen object poses (Un-Obj), unseen camera poses (Un-Cam), and their joint variations (Un-ObjCam). Avg. denotes the mean across three benchmarks.}
    \label{tab:spatial_generalization}
    \setlength{\tabcolsep}{3.5pt}
    \renewcommand{\arraystretch}{1.3}
    \resizebox{\textwidth}{!}{
    \begin{tabular}{lcccccccccccc}
        \toprule
        \multirow{2}{*}{Method}
        & \multicolumn{4}{c}{Un-Obj}
        & \multicolumn{4}{c}{Un-Cam}
        & \multicolumn{4}{c}{Un-ObjCam} \\
        \cmidrule(lr){2-5}
        \cmidrule(lr){6-9}
        \cmidrule(lr){10-13}
        & robosuite & ManiSkill & LIBERO-Spatial & Avg. & robosuite & ManiSkill & LIBERO-Spatial & Avg. & robosuite & ManiSkill & LIBERO-Spatial & Avg. \\
        \midrule
        ACT
        & 28.0 & 18.0 & 63.0 & 36.3  
        & 24.0 & 14.0 & 31.0 & 23.0
        & 16.0 & 6.0 & 23.0 & 15.0 \\

        DP
        & 16.0 & 13.0 & 45.0 & 24.7
        & 0.0 & 4.0 & 24.0 & 9.3
        & 0.0 & 0.0 & 13.0 & 4.3 \\

        SmolVLA
        & 55.0 & 28.0 & 73.0 & 52.0  
        & 50.0 & 20.0 & 65.0 & 45.0
        & 30.0 & 17.0 & 60.0 & 35.7 \\

        SmolVLA+Pl
        & 60.0 & 30.0 & 86.0 & 58.7
        & 70.0 & 37.0 & 80.0 & 62.3
        & 55.0 & 30.0 & 71.0 & 52.0\\

        $\pi_{0.5}$
        & 65.0 & 33.0 & \textbf{90.0} & 62.7
        & 55.0 & 28.0 & 84.0 & 55.7
        & 40.0 & 20.0 & 75.0 & 45.0\\

        Gaia-VLA& \textbf{72.0} & \textbf{34.0} & 88.0
        & \textbf{64.7}
        & \textbf{78.0} & \textbf{40.0} & \textbf{87.0}
        & \textbf{68.3}
        & \textbf{62.0} & \textbf{33.0} & \textbf{83.0}
        & \textbf{59.3}\\
        \bottomrule
    \end{tabular}
    }
\end{table}

\begin{figure}[!tb]
    \centering
    \includegraphics[width=.76\linewidth]{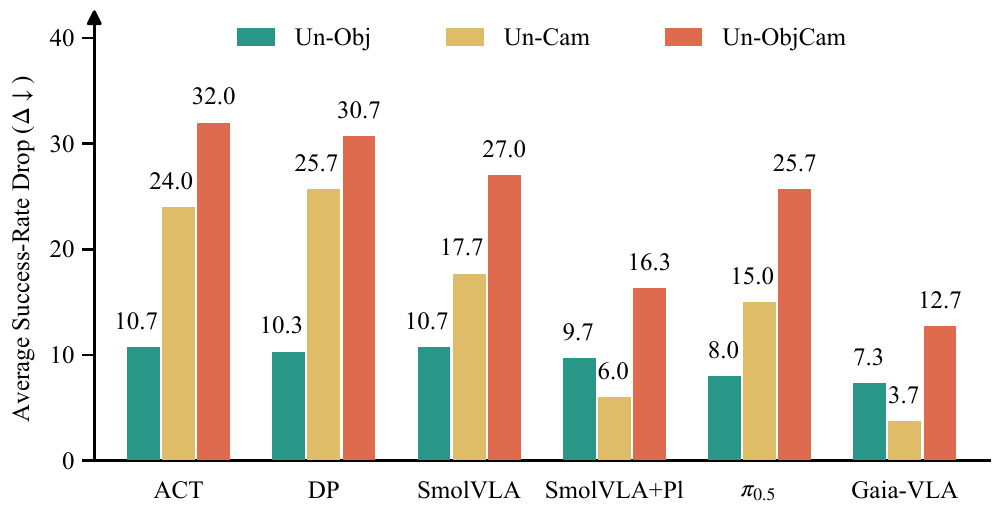}
   \caption{\textbf{Average success-rate drops under spatial variations.}
Comparison of six manipulation policies under Un-Obj, Un-Cam, and Un-ObjCam, measured relative to ID-ObjCam and averaged across robosuite, ManiSkill, and LIBERO-Spatial. Lower values indicate smaller performance degradation.}
    \label{fig:Qua}
\end{figure}

\noindent
\textbf{Sensitivity to Spatial Variations.} As shown in Fig.~\ref{fig:Qua}, ACT, DP, SmolVLA, and $\pi_{0.5}$ exhibit larger average success-rate drops under Un-Cam than under Un-Obj, with DP showing the largest difference, decreasing by 25.7 under Un-Cam compared with 10.3 under Un-Obj. In contrast, SmolVLA+Pl and Gaia-VLA exhibit smaller drops of 6.0 and 3.7 under Un-Cam, compared with 9.7 and 7.3 under Un-Obj, respectively. These contrasting trends indicate different sensitivities to spatial variations, with geometry-conditioned policies showing better performance retention under camera viewpoint changes.

\noindent
\textbf{Effect of Geometric Conditioning.} Compared with SmolVLA, SmolVLA+Pl improves the average success rate by 6.7\%, 17.3\%, and 16.3\% under Un-Obj, Un-Cam, and Un-ObjCam, respectively. The larger gains under camera pose variations suggest that explicit camera geometry is particularly beneficial for generalization to unseen viewpoints. Gaia-VLA further outperforms SmolVLA+Pl by 6.0\%, 6.0\%, and 7.3\% across the three OOD settings, respectively, with the largest improvement observed under joint object and camera pose variations. 

\noindent
\textbf{Joint Spatial Generalization.} Although Gaia-VLA outperforms $\pi_{0.5}$ by only 1.3\% under ID-ObjCam and 2.0\% under Un-Obj, the margins increase to 12.7\% under Un-Cam and 14.3\% under Un-ObjCam. Under Un-ObjCam, Gaia-VLA outperforms $\pi_{0.5}$ on robosuite, ManiSkill, and LIBERO-Spatial by 22.0\%, 13.0\%, and 8.0\%, respectively. Relative to ID-ObjCam, $\pi_{0.5}$ exhibits a success-rate drop of 25.7 under Un-ObjCam, whereas Gaia-VLA shows a smaller drop of 12.7.

\begin{figure}[!tb]
    \centering
    \includegraphics[width=.94\linewidth]{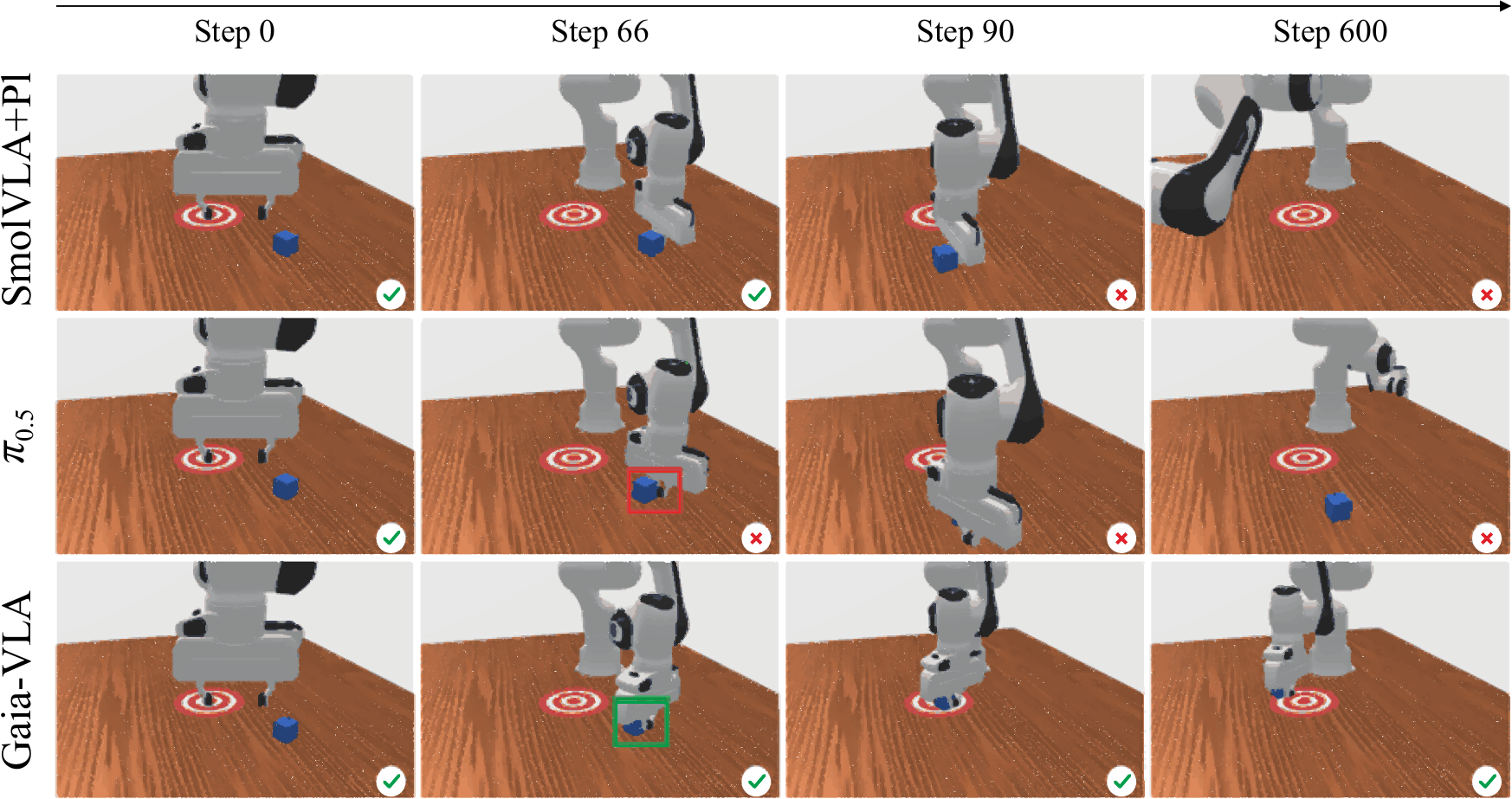}
    \caption{\textbf{Qualitative comparison of cube transfer trajectories.} Execution snapshots of SmolVLA+Pl, $\pi_{0.5}$, and Gaia-VLA at selected time steps under the same initial configuration. Green and red markers indicate successful and failed execution states, respectively.}
    \label{fig:Qualitative}
\end{figure}

\noindent
\textbf{Qualitative Results.} Fig.~\ref{fig:Qualitative} presents a qualitative comparison on the cube transfer task. SmolVLA+Pl fails during object manipulation, while $\pi_{0.5}$ fails to grasp the cube. In contrast, Gaia-VLA successfully grasps the cube and transfers it to the target location.

\subsection{Ablation Studies}
To further evaluate the proposed geometric representation and geometry integration strategy, we conduct ablation studies on the Pick Place Can and Push Cube tasks under the Un-ObjCam setting. Each ablation variant is independently trained with different random seeds, and we report the mean success rate and standard deviation across runs.

\begin{figure}[!tb]
    \centering
    \includegraphics[width=.72\linewidth]{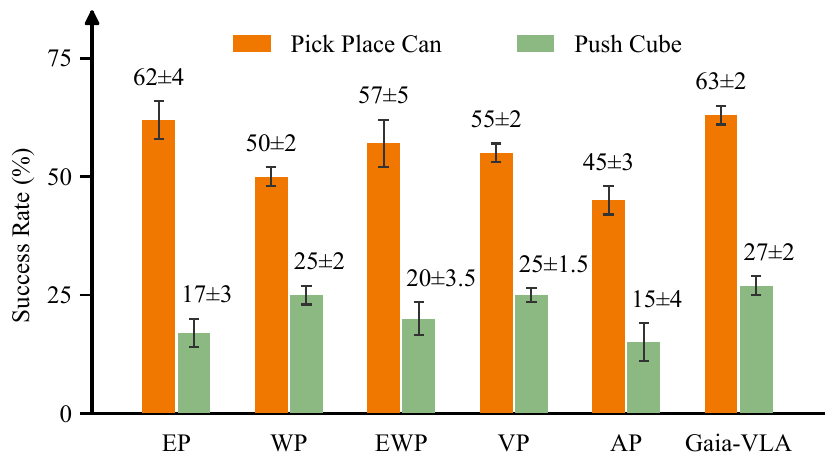}
\caption{\textbf{Ablation studies on geometric conditioning configurations and geometric injection strategies.} The first compares EP, WP, EWP, and Gaia-VLA under different geometric conditioning configurations, while the second compares VP, AP, and Gaia-VLA under different geometry injection strategies. Bars represent mean success rates on the Pick Place Can and Push Cube tasks, and error bars indicate standard deviations across repeated runs.}
    \label{fig:Ab_results}
\end{figure}

\noindent
\textbf{Effect of Geometric Conditioning Configurations.} We compare Gaia-VLA with three geometric conditioning variants, world-frame geometry (WP), end-effector-relative camera pose (EP), and dual-reference-frame fusion (EWP). As shown in Fig.~\ref{fig:Ab_results}, Gaia-VLA achieves an average success rate of 45.0\%, outperforming WP by 7.5\%, with a larger gain of 13.0\% on the complex Pick Place Can task. Gaia-VLA improves the success rate on Push Cube from 17.0\% to 27.0\% over EP. Compared with EP, Gaia-VLA improves the success rates on Pick Place Can and Push Cube by 1.0\% and 10.0\%, respectively, indicating that region-level observation geometry provides additional spatial information beyond relative camera poses. EWP combines geometry from two reference frames but achieves an average success rate of 38.5\%, 6.5\% below Gaia-VLA. Incorporating an additional reference frame therefore does not improve performance under the evaluated fusion strategy.

\noindent\textbf{Comparison of Geometry Integration Strategies.}
We compare Gaia-VLA with two geometry integration strategies, injecting geometric features into the VLM (VP) and directly incorporating them into the Action Expert (AP). As shown in Fig.~\ref{fig:Ab_results}, Gaia-VLA achieves the highest average success rate of 45.0\%, outperforming VP and AP by 5.0\% and 15.0\%, respectively. AP performs worse than VP, showing that directly injecting geometry into the Action Expert does not necessarily improve performance. Although both AP and Gaia-VLA incorporate geometry into the Action Expert, TGA uses geometry-conditioned attention to connect global task semantics with intermediate action representations, rather than directly injecting geometric features. Compared with VP, TGA incorporates end-effector-relative geometry into the Action Expert's intermediate representations, allowing geometric information to guide action generation more directly.
 
\subsection{Real-World Experiments}
We conduct real-world experiments using the Galaxea R1 Pro on two manipulation tasks, Drawer Open-and-Close (DOC) and Tabletop Workpiece Grasping (TWG). For each task, we collect 50-100 demonstrations. As shown in Fig. ~\ref{fig:real-robot}, the external camera is mounted on the robot's head, and its position and orientation can be adjusted. We estimate the pose of each camera using AprilTags~\cite{AprilTag}. Following the simulation evaluation protocol, we evaluate four spatial configurations: ID-ObjCam, Un-Obj, Un-Cam, and Un-ObjCam, and we compare Gaia-VLA with $\pi_{0.5}$ and SmolVLA+Pl. Each policy is evaluated over 20 trials per task under each spatial configuration.

\noindent
\textbf{Quantitative Results.} 
As shown in Table~\ref{tab:real_world}, under ID-ObjCam, Gaia-VLA achieves a success rate of 70.0\% on the DOC task, matching $\pi_{0.5}$ and outperforming SmolVLA+Pl. Under Un-Obj and Un-Cam, the average success rate of $\pi_{0.5}$ decreases by 20.0 and 57.5, respectively, indicating greater sensitivity to camera viewpoint changes than to object position shifts. In contrast, SmolVLA+Pl exhibits performance drops of 27.5 and 15.0 under Un-Obj and Un-Cam settings, respectively. Its average success rate of 47.5\% under Un-Cam exceeds the 22.5\% of $\pi_{0.5}$, suggesting that explicit Plücker-ray encoding may help mitigate performance degradation caused by camera viewpoint changes. Gaia-VLA further improves the success rates to 57.5\% and 65.0\% under Un-Obj and Un-Cam setting, respectively. Under the more challenging Un-ObjCam setting, Gaia-VLA achieves the highest average success rate of 55.0\%, compared with 35.0\% for SmolVLA+Pl and 12.5\% for $\pi_{0.5}$, while exhibiting the smallest performance drop of 22.5, compared with 27.5 and 67.5, respectively. 

\begin{table}[!htbp]
    \centering
    \caption{Real-world manipulation success rates (\%) under different spatial generalization settings.}
    \label{tab:real_world}

    \footnotesize
    \setlength{\tabcolsep}{2pt}
    \renewcommand{\arraystretch}{1.3}

    \begin{tabular*}{\textwidth}{
        @{\extracolsep{\fill}}l*{12}{c}@{}
    }
        \toprule

        Method
        & \multicolumn{3}{c}{ID-ObjCam}
        & \multicolumn{3}{c}{Un-Obj}
        & \multicolumn{3}{c}{Un-Cam}
        & \multicolumn{3}{c}{Un-ObjCam} \\

        \cmidrule(lr){2-4}
        \cmidrule(lr){5-7}
        \cmidrule(lr){8-10}
        \cmidrule(l){11-13}

        & TWG & DOC & Avg.
        & TWG & DOC & Avg. ($\downarrow\Delta$)
        & TWG & DOC & Avg. ($\downarrow\Delta$)
        & TWG & DOC & Avg. ($\downarrow\Delta$) \\

        \midrule

        $\pi_{0.5}$
        & \textbf{90.0\%} & 70.0\% & \textbf{80.0\%}
        & \textbf{70.0\% }& 50.0\% & \textbf{60.0\%} ($\downarrow$20.0)
        & 20.0\% & 25.0\% & 22.5\% ($\downarrow$57.5)
        & 15.0\% & 10.0\% & 12.5\% ($\downarrow$67.5) \\

        SmolVLA+Pl
        & 70.0\% & 55.0\% & 62.5\%
        & 40.0\% & 30.0\% & 35.0\% ($\downarrow$27.5)
        & 50.0\% & 45.0\% & 47.5\% ($\downarrow$15.0)
        & 45.0\% & 25.0\% & 35.0\% ($\downarrow$27.5) \\

        Gaia-VLA
        & 85.0\% & \textbf{70.0\%} & 77.5\%
        & 60.0\% & \textbf{55.0\%} & 57.5\% ($\downarrow$20.0)
        & \textbf{70.0\%} & \textbf{60.0\%} & \textbf{65.0\%} ($\downarrow$12.5)
        & \textbf{65.0\%} & \textbf{45.0\% }& \textbf{55.0\%} ($\downarrow$22.5) \\

        \bottomrule
    \end{tabular*}
\end{table}

\noindent
\input{real-world-result}
\textbf{Qualitative Results.} Fig.~\ref{fig:real_world_ood} presents a qualitative comparison of three policies on the DOC under Un-ObjCam. SmolVLA+Pl successfully opens the drawer but becomes stuck in repetitive motions during the closing stage, failing to complete the task. In contrast, $\pi_{0.5}$ fails at multiple interaction stages, while Gaia-VLA successfully completes both drawer opening and closing.

%% file: real-world-result.tex
\begin{figure}[!tb]
    \centering
    \includegraphics[width=.82\linewidth]{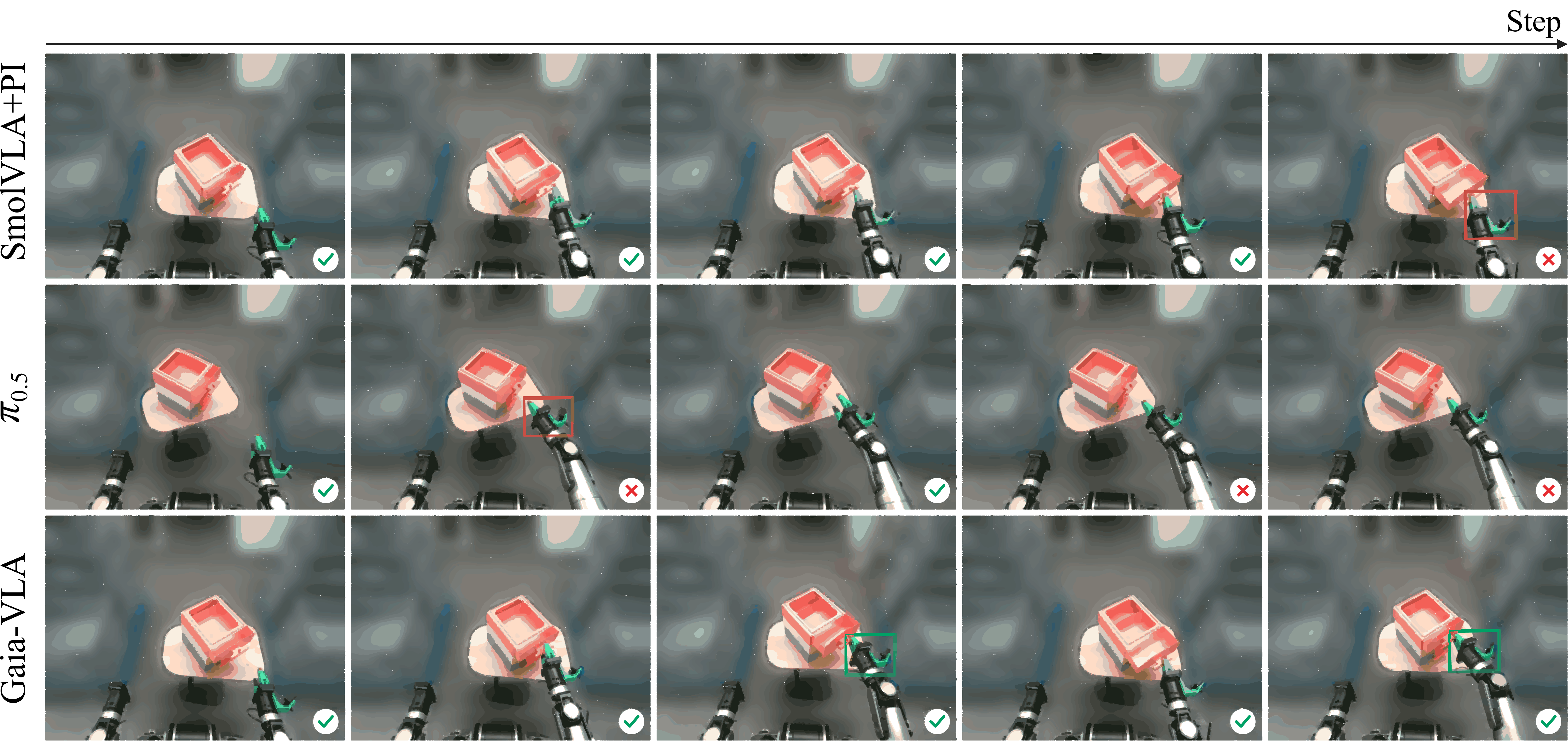}
    \caption{\textbf{Qualitative comparison under Un-ObjCam.} Execution sequences of SmolVLA+Pl, $\pi_{0.5}$, and Gaia-VLA on the Drawer Open-and-Close task. Green checkmarks and red crosses indicate successful and failed execution stages, respectively.}
    
    \label{fig:real_world_ood}
\end{figure}

%% file: sec/Conclution.tex
\section{Conclusion}
In this paper, we propose Gaia-VLA, a hierarchical VLA framework that guides action generation with end-effector-relative observation geometry through Task-guided Geometry-aware Attention. Under jointly unseen object and camera poses, Gaia-VLA achieves an average success rate of 59.3\% across three simulation benchmarks, outperforming SmolVLA+Pl and \(\pi_{0.5}\) by 7.3\% and 14.3\%, respectively. Real-world experiments and ablation studies further support its effectiveness. Future work will explore active viewpoint adjustment to address occlusion, which remains a limitation of passive visual observations.

%% file: sec/X_suppl.tex
\section{\textbf{Simulation Experiments and Implementation Details}}

\subsection{Simulation Benchmarks}

We evaluate Gaia-VLA on 22 manipulation tasks across three simulation benchmarks: robosuite, ManiSkill, and LIBERO-Spatial.
Robosuite and LIBERO-Spatial use the MuJoCo physics engine, whereas ManiSkill uses SAPIEN/PhysX.

\begin{figure}[!b]
    \centering
   \includegraphics[width=.60\linewidth]{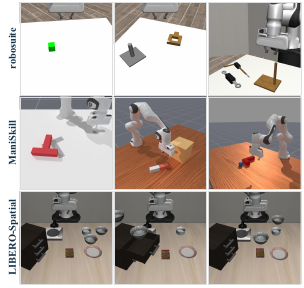}
    \caption{\textbf{Representative initial scenes from three simulation benchmarks.} From top to bottom, the rows show Lift, Assembly Square, and Tool Hang from robosuite, Push T, Peg Insertion Side, and Pull Cube Tool from ManiSkill, and Between, TopDrawer, and OnRamekin from LIBERO-Spatial. Tasks are arranged from left to right within each row. }
    \label{fig:supp_sim_tasks}
\end{figure}

\noindent\textbf{robosuite.} We evaluate five tasks, Lift, Pick Place Can, Assembly Square, Stack, and Tool Hang.
These tasks involve lifting a cube, transferring a can to a designated target, aligning a square nut with a peg, stacking cubes, and assembling a support before hanging a tool.
The tasks involve different levels of spatial precision and manipulation complexity.
Fig.~\ref{fig:supp_sim_tasks} (top row) shows representative initial scenes from Lift, Assembly Square, and Tool Hang.

\noindent\textbf{ManiSkill.} We evaluate seven tasks: Push, Lift Upright, Roll Ball, Peg Insertion Side, Stack Cube, Push T, and Pull Cube Tool.
The tasks involve pushing or rolling objects toward target regions, reorienting a peg, inserting a peg, stacking cubes, aligning a T-shaped object, and retrieving a cube using a tool.
This selection covers varied contact interactions, positional and orientational constraints, and tool-mediated manipulation.
Fig.~\ref{fig:supp_sim_tasks}  (middle row) shows the initial scenes of Push T, Peg Insertion Side, and Pull Cube Tool.

\noindent\textbf{LIBERO-Spatial.} We evaluate all ten LIBERO-Spatial tasks, Between, NextToRamekin, NextToPlate, TableCenter, OnCookieBox, TopDrawer, OnRamekin, NextToCookieBox, OnStove, and OnCabinet.
All tasks require placing a specified black bowl on a plate, with the target bowl distinguished by its initial location or spatial relationship to surrounding objects.
This benchmark evaluates manipulation under diverse spatial configurations and language-specified spatial relationships.
Fig.~\ref{fig:supp_sim_tasks} (bottom row) shows the initial scenes of Between, TopDrawer, and OnRamekin, with the target bowl located between the plate and ramekin, in the top drawer of a cabinet, and on a ramekin, respectively.
\begin{table}[!htbp]
\centering
\caption{\textbf{Training object and camera configurations for representative tasks.} Object $X/Y$ ranges indicate the empirical bounds of initial target-object positions in the simulator world frame (mm).
Camera sampling is parameterized by reference point $\mathbf{o}$ and radius $\rho$ (m), azimuth $\varphi$ and elevation $\psi$ (degrees).
Dashes indicate values repeated from the preceding row.}
\label{tab:supp_training_positions}
\begingroup
\footnotesize
\setlength{\tabcolsep}{3pt}
\renewcommand{\arraystretch}{1.18}
\begin{tabular*}{\textwidth}{@{\extracolsep{\fill}}lcccccc@{}}
\hline
Task & Object X & Object Y & Camera $\mathbf{o}$ & Camera $\varphi$ & Camera $\psi$ & Camera $\rho$ \\
\hline
Can & $[-174.253,174.411]$ & $[-174.951,174.706]$ & $(0,0,0.8)$ & $[-60,60]$ & $[20,50]$ & $[0.7,1.2]$ \\
\hline
PushCube & $[-223.782,128.123]$ & $[-173.152,168.716]$ & $(0,0,0)$ & --- & --- & $[0.45,0.70]$ \\
\hline
Between & $[-80.789,-37.017]$ & $[186.554,224.322]$ & $(0,0,0.82)$ & $[-20,20]$ & $[40.195,60.195]$ & $[0.9259,1.1317]$ \\
\hline
\end{tabular*}
\endgroup
\end{table}

\begin{table}[!htbp]
\centering
\caption{\textbf{Task-specific spatial sampling parameters.}
Distances are in millimeters in the simulator world frame, with displayed values rounded to three decimal places.
$N_{\mathrm{eval}}$ denotes the number of test states per stratum.
Sampling uses full-precision thresholds and the specified interval boundaries.}
\label{tab:supp_position_parameters}
\begingroup
\footnotesize
\setlength{\tabcolsep}{3pt}
\renewcommand{\arraystretch}{1.18}
\begin{tabular*}{\textwidth}{@{\extracolsep{\fill}}lcccccc@{}}
\hline
Task & P0 & P1 & P2 & P3 & P4 & $N_{\mathrm{eval}}$ \\
\hline
Can & $\sigma_{\mathrm{xy}}=10$ & $\delta_{n}\geq25,\ \delta_{b}\geq30$ & $\delta_{o}\in[5,25]$ & $\delta_{o}\in[20,40]$ & $\delta_{o}\in[40,80]$ & 20 \\
\hline
PushCube & $\delta_{n}\leq10.263$ & $\delta_{n}\geq16.380$ & $\delta_{b}\in[5.128,17.093]$ & $\delta_{b}\in[17.093,34.187]$ & $\delta_{b}\in(34.187,68.374]$ & 20 \\
\hline
Between & $\delta_{n}\leq2.803$ & $\delta_{n}\geq3.855$ & $\delta_{b}\in[0.567,1.888]$ & $\delta_{b}\in(1.888,3.777]$ & $\delta_{b}\in(3.777,7.553]$ & 20 \\
\hline
\end{tabular*}
\endgroup
\end{table}
\begin{table}[!htbp]
\centering
\caption{\textbf{External-camera test configurations.} Test $\varphi$, $\psi$, and $\rho$ specify the sampled-view ranges; angles are in degrees and distances in meters. A dash denotes the same entry as the preceding row.}
\label{tab:supp_camera_parameters}
\begingroup
\footnotesize
\setlength{\tabcolsep}{3pt}
\renewcommand{\arraystretch}{1.18}
\begin{tabular*}{\columnwidth}{@{\extracolsep{\fill}}lccc@{}}
\hline
Task & Test $\varphi$ & Test $\psi$ & Test $\rho$ \\
\hline
Can & $[-90,90]$ & $[30,60]$ & $[0.7,1.2]$ \\
\hline
PushCube & --- & --- & $[0.45,0.70]$ \\
\hline
Between & $[-45,45]$ & $[40.195,60.195]$ & $[0.9259,1.1317]$ \\
\hline
\end{tabular*}
\endgroup
\end{table}
\subsection{Spatial Evaluation Settings}
\textbf{Training configurations.} Tab.~\ref{tab:supp_training_positions} summarizes the training configurations of three representative tasks, Can, PushCube, and Between.
The object ranges specify the empirical bounds of the target object's initial X and Y coordinates in the simulator world frame.
Camera positions are sampled around a reference point $\mathbf{o}$, using azimuth $\varphi$, elevation $\psi$, and radius $\rho$.
For Can and PushCube, the training azimuth and elevation ranges are $[-60^\circ,60^\circ]$ and $[20^\circ,50^\circ]$, respectively.
Camera orientations are determined by look-at targets sampled within $\mathbf{o}+[-0.15,0.15]^3$ m for Can and $[-0.2,0]\times[-0.1,0.1]\times[-0.2,0]$ m for PushCube, while the look-at target is fixed at $\mathbf{o}$ for Between.

\textbf{Position strata.} Tab.~\ref{tab:supp_position_parameters} defines five initial-position strata based on the convex hull U of the training target-object positions in the XY plane.
P0 contains positions near training samples, while P1 and P2 cover sparsely sampled interior regions and positions near the hull boundary, respectively. P3 and P4 extend progressively farther outside the training convex hull.
We denote the distance to the hull boundary by  $\delta_{b}$ and the distance to the nearest training object position by $\delta_{n}$.

\textbf{Task-dependent thresholds.} For PushCube and Between, $\ell_{\mathrm{xy}}$ denotes the smaller of the training ranges along the X and Y axes.
P0 and P1 are sampled inside $U$, subject to $\delta_{b}>0.05\ell_{\mathrm{xy}}$ and the task-specific $\delta_{n}$ constraints in Tab.~\ref{tab:supp_position_parameters}. P2 also lies inside $U$, whereas P3 and P4 lie outside, with their $\delta_b$ intervals specified in Tab.~\ref{tab:supp_position_parameters}.
For Can, $P_0$ uses isotropic Gaussian perturbations in the $XY$ plane without a convex-hull constraint, while $P_1$ samples interior positions.
$P_2$-$P_4$ use offsets $\delta_o$ along the hull-edge normals, directed inward for $P_2$ and outward for $P_3$ and $P_4$.
These samples additionally satisfy $\delta_n \geq 12$ mm for $P_2$ and $\delta_n \geq 15$ mm for $P_3$ and $P_4$.

\noindent\textbf{Test camera configurations.} Tab.~\ref{tab:supp_camera_parameters} specifies the sampling ranges for test camera viewpoints.
Compared with the training configurations in Tab.~\ref{tab:supp_training_positions}, the test views extend the azimuth ranges for all three tasks and the elevation range for Can and PushCube.
Sampled camera positions are computed as $\mathbf{p}_{\mathrm{cam}}=\mathbf{o}+\rho(\cos\psi\cos\varphi,\cos\psi\sin\varphi,\sin\psi)$, using the reference points and look-at targets defined above.
For Can, the fixed camera positions are $\mathbf{p}_{\mathrm{fix},0}=(0.566,0.031,1.722)$ and $\mathbf{p}_{\mathrm{fix},1}=(0.377,-0.651,1.472)$ m, PushCube and Between use their native cameras.
Camera poses remain fixed within each episode, and paired evaluations share the same initial object states.

\subsection{Baseline implementations}\label{sec:supp_policy_implementation}

\noindent\textbf{ACT.} ACT uses an ImageNet-pretrained ResNet-18 and a Transformer with hidden dimension 512, eight attention heads, four encoder layers, and seven decoder layers.
It predicts 30-step action chunks with latent dimension 32 and KL weight 1.

\noindent\textbf{DP.} DP uses a U-Net with channel widths of 512, 1024, and 2048 to predict 30-step action sequences.
Training and inference use 100 DDPM steps with a squared-cosine noise schedule, without EMA.

\noindent\textbf{SmolVLA and SmolVLA+Pl.} Both models initialize their VLMs from SmolVLM2-500M-Video-Instruct, retaining the first 16 language layers and an Action Expert with hidden dimension 720.
They use $256\times256$ images, 30-step action chunks, and 10 flow-matching inference steps.
SmolVLA+Pl additionally encodes six-channel Pl\"ucker ray maps using a five-stage CNN, with geometric and visual features separately normalized, concatenated, and linearly projected before the visual connector.

\noindent\textbf{$\boldsymbol{\pi}_{0.5}$.} We use publicly released pretrained checkpoints and execute five predicted actions before each new policy query.

\noindent\textbf{Gaia-VLA.} The global and local visual encoders are initialized from the same pretrained SigLIP weights with separate parameters.
The local connector projects features into the 720-dimensional Action Expert space, while geometric features are sampled on an $8\times8$ grid, yielding 64 aligned tokens per global image.
TGA uses a hidden dimension of 256, four attention heads, and a zero-initialized residual gate.
It operates before the final action projection at each flow-matching step, using 30-step action chunks and 10 inference steps.

All methods predict sequences of joint and gripper commands, which are denormalized using model-specific statistics and converted into robot controller commands.
After executing a predefined number of actions, each policy predicts a new action sequence from updated observations.

\section{Real-World Tasks and Success Criteria}
\label{sec:supp_real_tasks}
\begin{figure}[!tb]
\centering
\includegraphics[width=.94\linewidth]{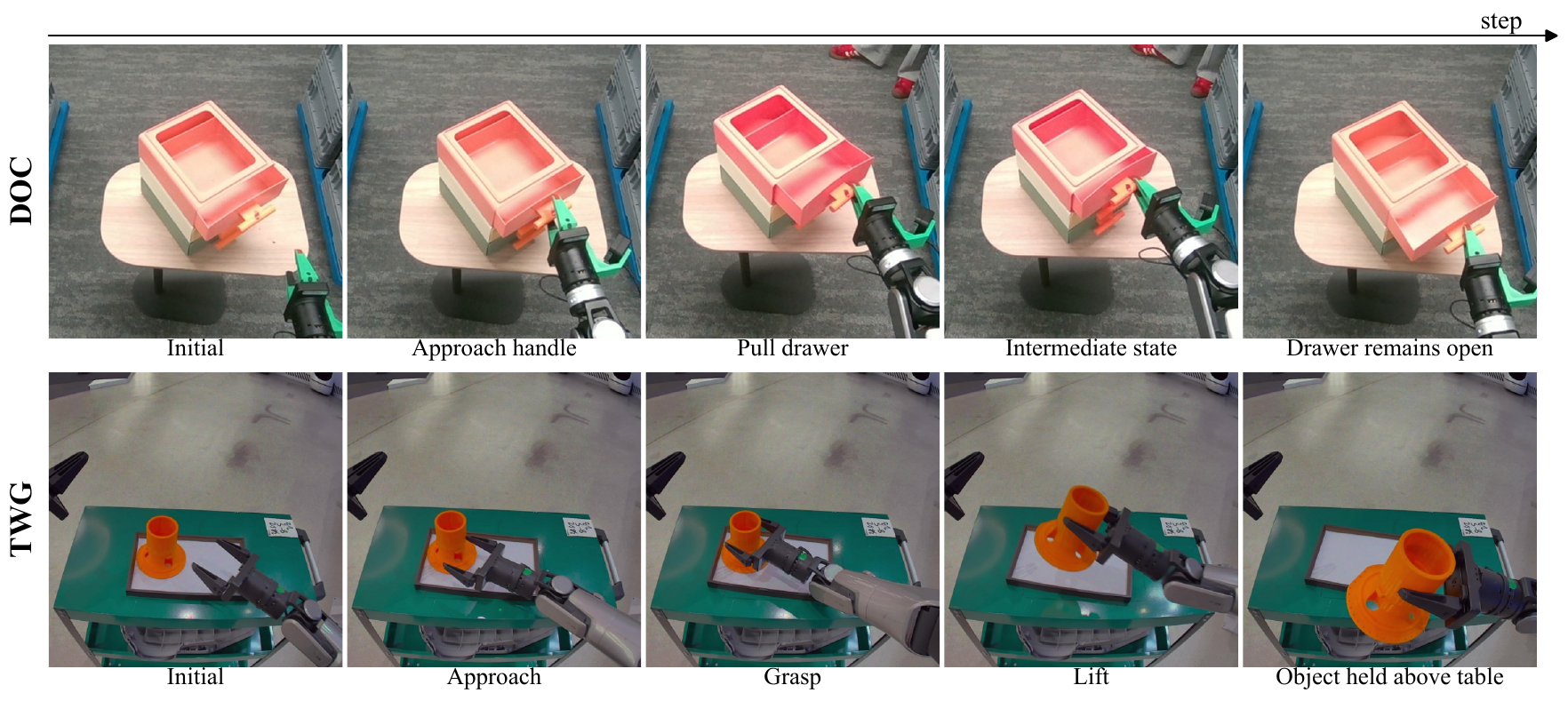}
\caption{\textbf{Representative real-world manipulation sequences.}
(Top) Drawer Open-and-Close (DOC), the robot pulls the drawer open and close it.
(Bottom) Tabletop Workpiece Grasping (TWG), the robot successfully grasps and lifts the target workpiece.}
\label{fig:supp_real_tasks}
\end{figure}

We describe the success and failure criteria for two real-world tasks: Drawer Open-and-Close (DOC) and Tabletop Workpiece Grasping (TWG).
Fig.~\ref{fig:supp_real_tasks} shows their representative initial scenes.

\textbf{Drawer Open-and-Close (DOC).}
The robot grasps the drawer handle, pulls the drawer outward, and then pushes it back.
Success requires an outward displacement of at least two-thirds of the drawer's full travel, followed by an inward displacement of at least two-thirds of the same distance within a single episode.
The full task succeeds only if both stages meet their criteria in sequence within the same episode; otherwise, the episode fails.

\textbf{Tabletop Workpiece Grasping (TWG).}
The robot grasps the orange target workpiece and lifts it from the tabletop.
Success requires the object to remain held by the gripper while reaching a vertical displacement of at least 7\,cm above its initial resting position.
An episode fails if it does not achieve this grasp-and-lift condition, for example because the gripper misses the object, only pushes it, or fails to lift it to the required height.

\section{More Discussion}

\subsection{Effect of Hierarchical Visual Processing}
\begin{figure}[!tb]
\centering
\includegraphics[width=.70\linewidth]{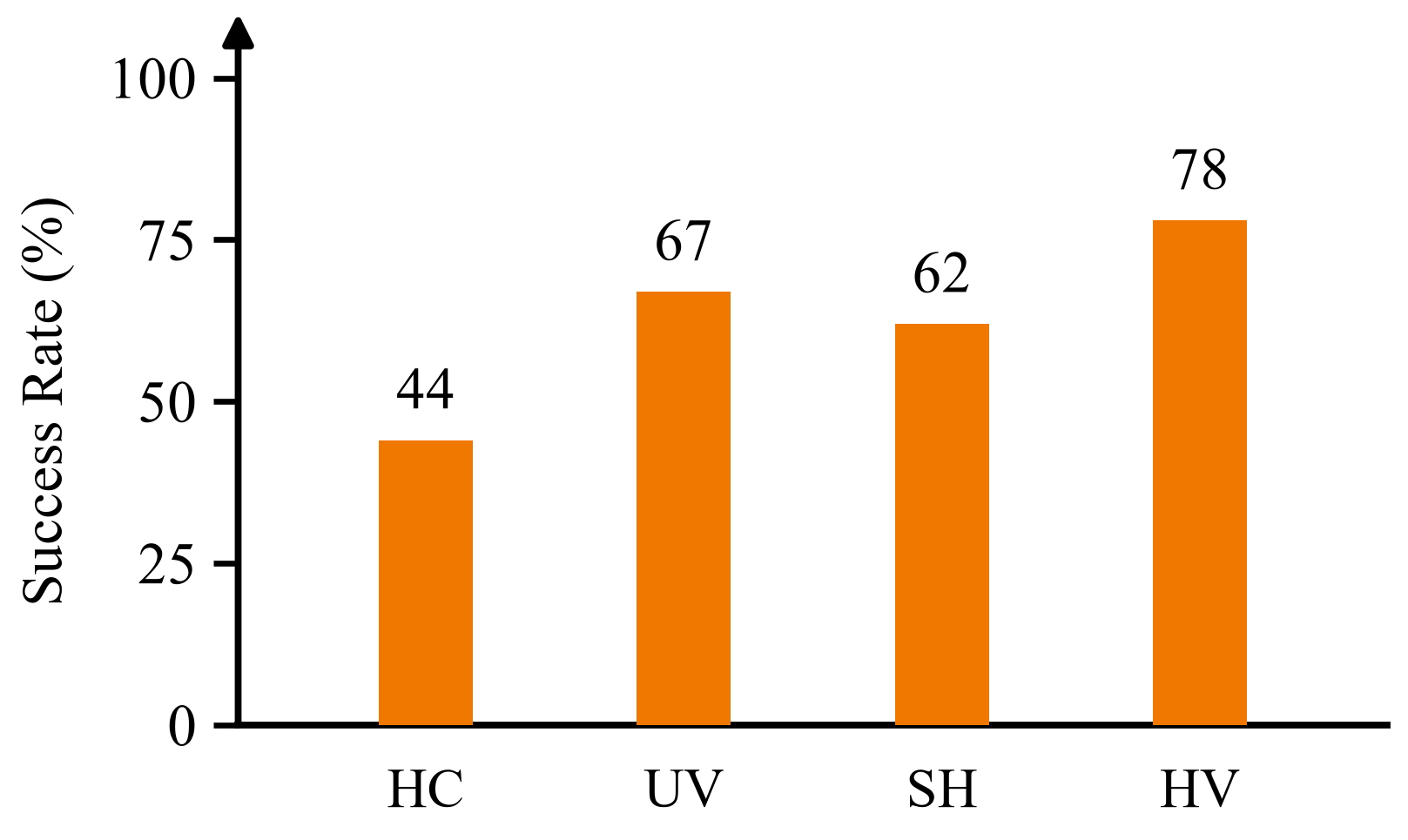}
\caption{\textbf{Effect of hierarchical visual processing on in-distribution task performance.}
Success rates of HC, UV, SH, and HV on the Can task under ID-ObjCam.
All configurations are evaluated without geometric conditioning to examine the contributions of wrist-view observations, hierarchical visual processing, and the assignment of global and local views to different model branches.}
\label{fig:supp_hierarchy}
\end{figure}
We evaluate four visual-processing configurations on the Can task under ID-ObjCam, using one head camera and one wrist camera with geometric conditioning disabled.
Unified Vision (UV) encodes both head and wrist images using the VLM's visual encoder and feeds their visual tokens into the VLM.
In contrast, Hierarchical Vision (HV) processes the head image through the VLM, while the wrist image is encoded by a separate visual encoder initialized from the same pretrained SigLIP weights.
The local encoder uses independent parameters and projects wrist-view features into the 720-dimensional Action Expert space through a local connector.
Head Copy (HC) replaces the wrist image in HV with a copy of the head image during training and evaluation. Swapped Hierarchical (SH) exchanges the head and wrist inputs between the two branches.

As shown in Fig.~\ref{fig:supp_hierarchy}, HV achieves a success rate of 78\%, compared with 44\% for HC, which replaces the wrist image with a copy of the head image.
With the architecture and number of image inputs unchanged, this comparison supports the contribution of wrist-view observations rather than an additional image input alone.
Compared with UV, which processes both views through the VLM, HV improves the success rate from 67\% to 78\%, showing the benefit of processing wrist-view observations separately in the Action Expert.
Swapping the head and wrist inputs between the two branches (SH) reduces the success rate from 78\% to 62\%, supporting the assignment of the head view to the VLM and the wrist view to the Action Expert.

\subsection{Effect of Object-Position Extrapolation under Randomized Camera Views}
\begin{figure}[!tb]
\centering
\includegraphics[width=\textwidth]{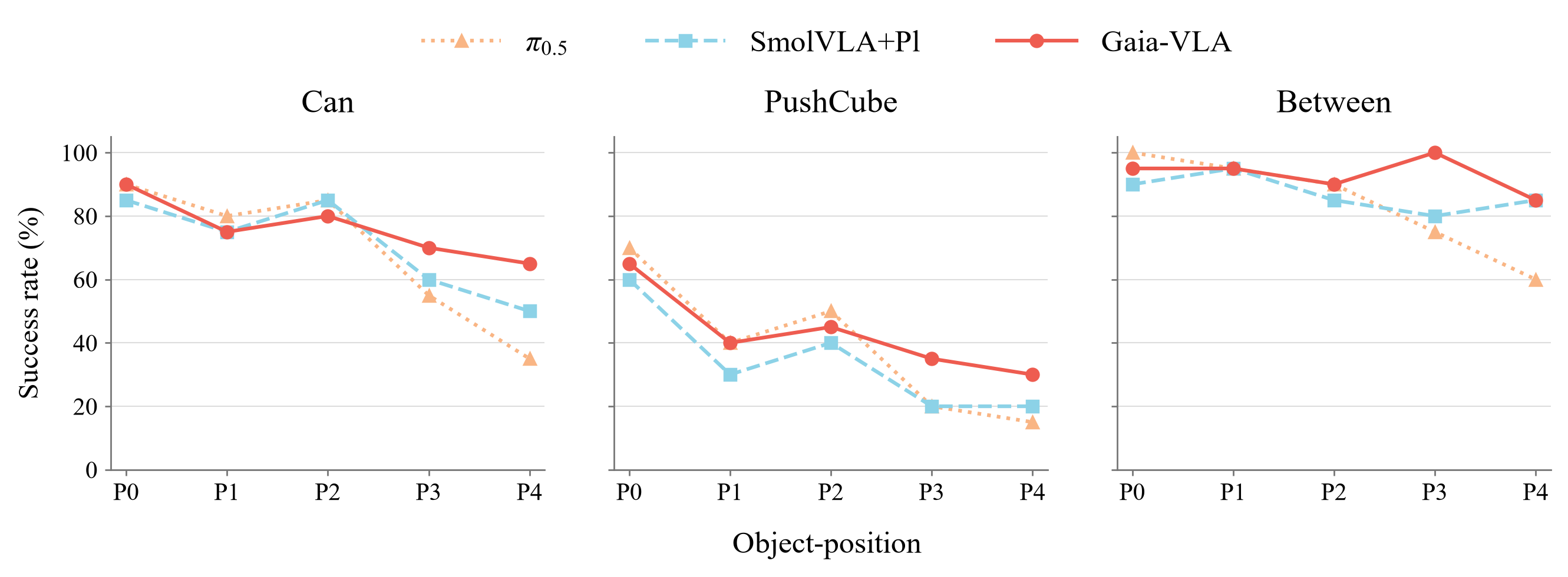}

\caption{\textbf{Success across object-position strata under randomized test views.}
Comparison of $\pi_{0.5}$, SmolVLA+Pl, and Gaia-VLA on Can, PushCube, and Between, extending the main-paper OOD3 (Un-ObjCam) evaluation. P0--P2 cover training-proximal positions, P3--P4 cover exterior extrapolation regions.}
\label{fig:supp_shift}
\end{figure}

To examine the effect of object-position shifts under randomized camera viewpoints, we evaluate Can, PushCube, and Between from robosuite, ManiSkill, and LIBERO-Spatial, respectively.
We compare Gaia-VLA against the pretrained VLA model $\pi_{0.5}$ and the geometry-aware baseline SmolVLA+Pl.
For each task, initial object positions are sampled from five strata, $P_0$-$P_4$, defined in Tab.~\ref{tab:supp_position_parameters}, with 20 test states per stratum.
Camera poses are sampled from the same test-view distribution in Tab.~\ref{tab:supp_camera_parameters} across all strata.
Fig.~\ref{fig:supp_shift} reports the success rates of the three policies across the five object-position strata.

As shown in Fig.~\ref{fig:supp_shift}, the success rates of $\pi_{0.5}$ decrease from 90\% to 35\% on Can and from 70\% to 15\% on PushCube between $P_0$ and $P_4$, corresponding to drops of 55 on both tasks.
In contrast, SmolVLA+Pl exhibits smaller drops of 35 and 40 on Can and PushCube, respectively.
Gaia-VLA further reduces these drops to 25 and 35, maintaining success rates of 65\% and 30\% at $P_4$.
On Between, $\pi_{0.5}$ decreases from 100\% to 60\%, whereas SmolVLA+Pl and Gaia-VLA retain success rates of 85\% at $P_4$.

At $P_0$, $\pi_{0.5}$ achieves the highest success rates on PushCube and Between, reaching 70\% and 100\%, respectively, while matching Gaia-VLA at 90\% on Can.
At $P_3$, Gaia-VLA achieves success rates of 70\%, 35\%, and 100\% on Can, PushCube, and Between, outperforming the stronger baseline by 10, 15, and 20, respectively.
At $P_4$, Gaia-VLA maintains success rates of 65\%, 30\%, and 85\%, exceeding the stronger baseline by 15 and 10 on Can and PushCube, while matching SmolVLA+Pl on Between.
These comparisons indicate that Gaia-VLA's advantage is more pronounced when target positions extend beyond the training distribution.

\begin{table}[!htbp]
\centering
\caption{\textbf{Stage-wise Failure Analysis under Spatial Variations.}
Stage success rates (\%) of Gaia-VLA on Can across four spatial evaluation settings, with 20 episodes per setting. Each stage is evaluated independently using all episodes as the denominator.}
\label{tab:supp_stages}
\begingroup
\small
\setlength{\tabcolsep}{2pt}
\renewcommand{\arraystretch}{1.25}
\begin{tabular*}{\columnwidth}{@{\extracolsep{\fill}}lcccc@{}}
\hline
Setting & Approach & Lift & Transfer & Placement \\
\hline
ID-ObjCam & 100 & 100 & 85 & 90 \\
Un-Obj & 60 & 55 & 55 & 35 \\
Un-Cam & 100 & 75 & 50 & 60 \\
Un-ObjCam & 85 & 75 & 55 & 65 \\
\hline
\end{tabular*}
\endgroup
\end{table}

\subsection{Stage-wise Failure Analysis under Spatial Variations}
To examine failures at different manipulation stages, we evaluate Gaia-VLA on the Can task under ID-ObjCam, Un-Obj, Un-Cam, and Un-ObjCam, with 20 episodes per setting.
We examine four manipulation stages: Approach, Lift, Transfer, and Placement.
Tab.~\ref{tab:supp_stages} reports the success rates of these stages, each evaluated independently over all 20 episodes rather than as conditional transition probabilities.

A common failure during the Transfer stage occurs after the object has been successfully grasped. Although the target remains visible in the global camera, temporary occlusion prevents the wrist camera from observing it during subsequent manipulation. As a result, the Action Expert lacks direct local visual information about the target, which can affect the subsequent transfer motion.

As shown in Tab.~\ref{tab:supp_stages}, under ID-ObjCam, Approach and Lift both achieve 100\% success rates, while Transfer and Placement reach 85\% and 90\%, respectively. Under Un-Obj, Approach and Lift decrease to 60\% and 55\%, while Placement drops to 35\%, representing a decrease of 55 relative to ID-ObjCam. Under Un-Cam, Approach remains at 100\%, whereas Lift, Transfer, and Placement decrease to 75\%, 50\%, and 60\%, respectively. Transfer exhibits the largest drop of 35, indicating that camera viewpoint changes primarily affect the later manipulation stages in this experiment. Under Un-ObjCam, the success rates of Approach, Lift, Transfer, and Placement are 85\%, 75\%, 55\%, and 65\%, respectively. The joint variation does not produce the lowest success rates at every stage. Overall, object-position shifts lead to substantial performance degradation in Approach and Placement, whereas camera viewpoint changes have a greater impact on Transfer.

\begin{figure}[!tb]
    \centering
    \includegraphics[width=\linewidth]{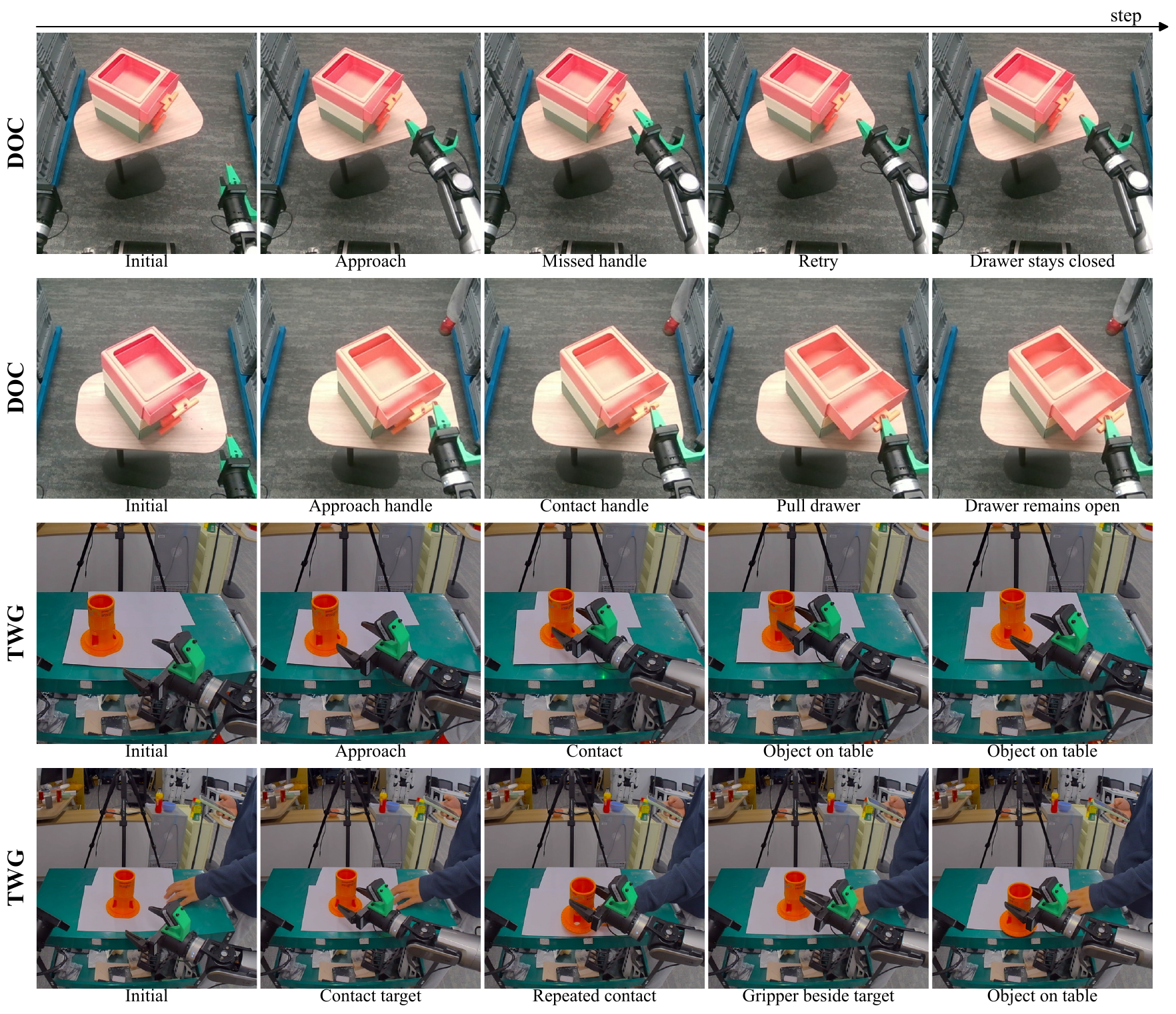}
    \caption{\textbf{Representative real-world failure cases of Gaia-VLA.}
    The first two rows show failures on Drawer Open-and-Close (DOC): failure to engage the drawer handle and failure to complete the closing stage after opening.
    The bottom two rows show failures on Tabletop Workpiece Grasping (TWG): unsuccessful grasping after target contact and repeated contact attempts with gripper misalignment.
    Each row shows successive execution stages from left to right.}
    \label{fig:supp_real_failures}
\end{figure}

\begin{samepage}
\subsection{Real-World Failure Analysis}

Fig.~\ref{fig:supp_real_failures} presents representative failure cases of Gaia-VLA on the DOC and TWG tasks.
On DOC, the robot sometimes fails to engage the drawer handle despite repeated attempts, leaving the drawer closed.
In other cases, the robot successfully pulls the drawer open but fails to complete the subsequent closing stage.
On TWG, the gripper may reach and contact the target workpiece without establishing a successful grasp, leaving the object on the tabletop.
Other failures involve repeated contact attempts followed by gripper misalignment, preventing the object from being lifted.
These failures indicate that precise gripper-target alignment and the completion of multi-stage manipulation remain challenging in real-world deployment.
\par
\end{samepage}